\documentclass{article}
\PassOptionsToPackage{dvipsnames,table}{xcolor}
\usepackage{aibl_arxiv}

\usepackage{amsmath,amsfonts,bm}

\def\eqref#1{equation~\ref{#1}}

\def\1{\bm{1}}

\DeclareMathAlphabet{\mathsfit}{\encodingdefault}{\sfdefault}{m}{sl}
\SetMathAlphabet{\mathsfit}{bold}{\encodingdefault}{\sfdefault}{bx}{n}

\usepackage{hyperref}
\usepackage{url}
\usepackage{booktabs}
\usepackage{graphicx}
\usepackage{float}
\usepackage{amsmath}
\usepackage{amssymb}
\usepackage{array}
\usepackage{xcolor}
\usepackage{multirow}
\usepackage{colortbl}
\usepackage{pifont}
\usepackage{tocloft,titletoc}

\definecolor{ours}{RGB}{232,242,252}
\newcommand{\oqer}{OQER}
\newcommand{\oqerlab}{OQER (ours)}
\newcommand{\cmark}{\textcolor{green!60!black}{\ding{51}}}\newcommand{\xmark}{\textcolor{red!80!black}{\ding{55}}}
\floatstyle{ruled}\newfloat{algorithm}{tbp}{loa}\floatname{algorithm}{Algorithm}\floatstyle{plain}   
\newcommand{\Rnet}{R_{\mathrm{net}}}
\newif\ifrevcolor \revcolorfalse
\DeclareRobustCommand{\rev}[1]{\ifrevcolor{\color{blue}#1}\else#1\fi}

\newif\ifchgcolor \chgcolorfalse

\usepackage{pgfplots}
\pgfplotsset{compat=1.18}
\usepgfplotslibrary{groupplots}
\definecolor{cOQER}{RGB}{0,90,181}
\definecolor{cACT}{RGB}{213,62,0}
\newif\ifjharxivcolor \jharxivcolorfalse
\DeclareRobustCommand{\jharxiv}[1]{\ifjharxivcolor{\color{red}#1}\else#1\fi}
\newenvironment{jharxivblock}{\ifjharxivcolor\color{red}\fi}{}
\newcommand{\jharxivon}{\ifjharxivcolor\color{red}\fi}
\newif\ifrebcolor \rebcolorfalse
\DeclareRobustCommand{\reb}[1]{\ifrebcolor{\color{blue}#1}\else#1\fi}
\newenvironment{rebblock}{\ifrebcolor\color{blue}\fi}{}
\newcommand{\rebcol}{\ifrebcolor\color{blue}\fi}
\providecommand{\minor}[1]{#1}
\newif\ifrebnum \rebnumfalse
\newcommand{\rebtab}[1]{\ifrebnum\addtocounter{table}{-1}\renewcommand{\thetable}{R#1}\def\theHtable{R#1}\fi}

\newcommand\affillogo[3][]{%
  \if\relax\detokenize{#1}\relax
    \raisebox{\dimexpr 0.33em-0.5\height\relax}{\includegraphics[height=#3]{#2}}%
  \else
    \BeginAccSupp{method=escape,ActualText={#1}}\raisebox{\dimexpr 0.33em-0.5\height\relax}{\includegraphics[height=#3]{#2}}\EndAccSupp{}%
  \fi}
\renewcommand\aiblresource[2]{{\sffamily\bfseries\small #1:} {\footnotesize\rlap{\url{#2}}}\par}
\renewcommand{\bibfont}{\small}

\begin{document}

\aiblmaketitle
  {Fixing the Errors That Flip Answers: Output-Weighted Low-Rank Correction for Quantized Vision-Language Models}
  {Jihyung Ko, \ Sanghyun Jo, \ Kyungsu Kim$^{\dagger}$}
  {\affillogo{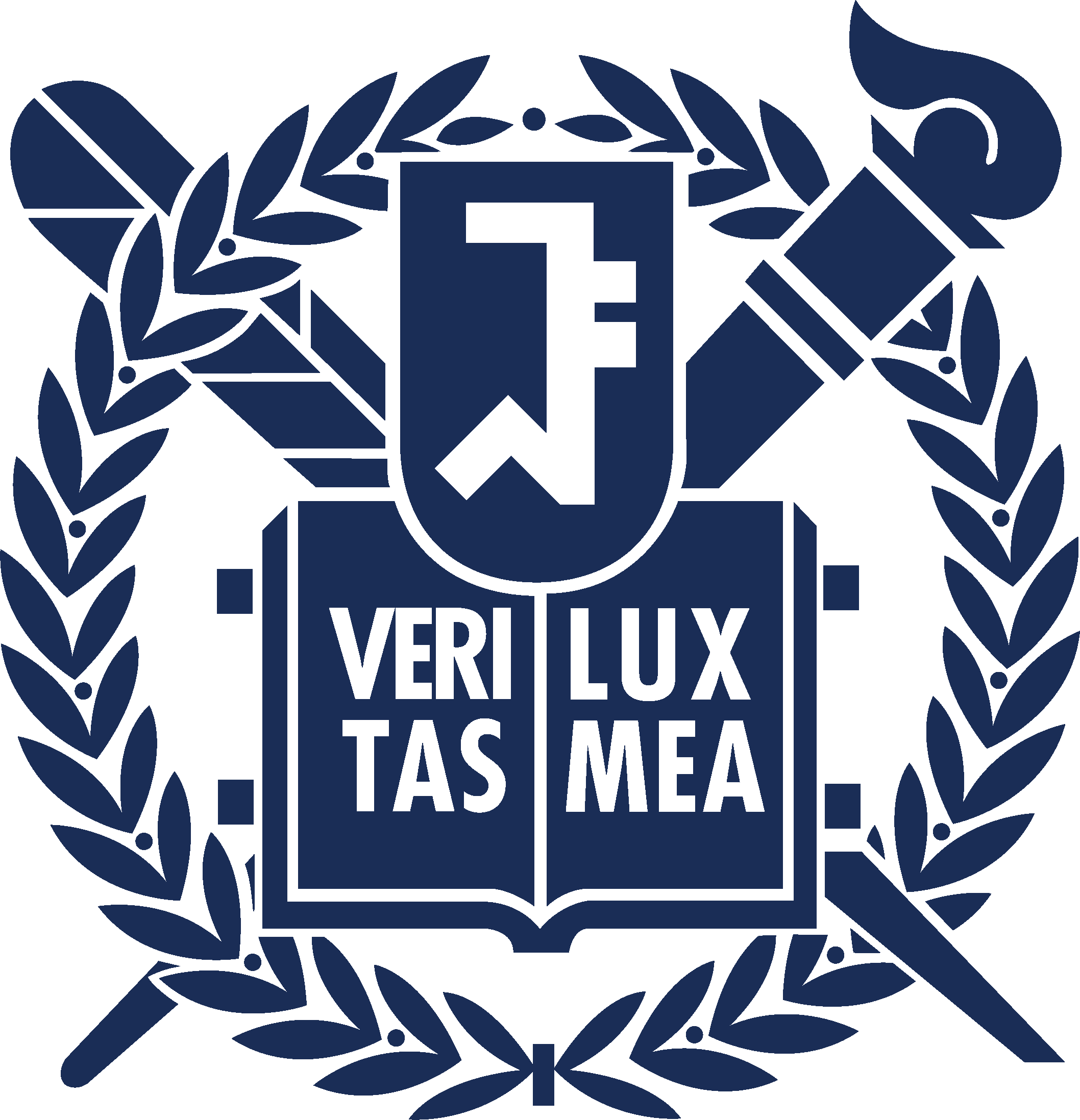}{15pt}\,Seoul National University\\[0.15em]
   {\small $^{\dagger}$corresponding author: \texttt{kyskim@snu.ac.kr}}}
  {A small low-rank correction added to a low-bit vision-language model (VLM) can repair only part of its quantization error. We ask which error directions such a limited correction budget should repair to preserve the answers of the full-precision (FP16) teacher. Starting from the observation that flips concentrate where the teacher's answer margin is small, so that small output changes decide them, we weight the low-rank reconstruction of the quantization residual by input-activation statistics and by the second moment of an output gradient that measures how strongly each output direction moves the answer; we call this output-weighted quantization error reconstruction OQER. With the same correction storage (rank 64, $+0.4$ bits/weight) on a 3-bit LLaVA-1.5-7B, it removes $57.5\%$ (POPE) and $33.1\%$ (MME) of the teacher disagreements, against $34.3\%$ and $16.6\%$ for activation-weighted reconstruction, and at rank 32, half the extra storage, it still exceeds activation-weighted rank 64. The gain holds on top of the MBQ and QIG quantizers, on LLaVA-1.5-13B and Qwen2.5-VL-7B. In the tested settings, retaining the structure and alignment of the output weighting improves fidelity, and several output gradients are effective. \reb{Code will be released upon publication.}}
  {
   \aiblresource{Project Page}{https://jihyungko.github.io/oqer/}
   \aiblresource{Lab}{https://aibl.snu.ac.kr}}

\section{Introduction}
Quantizing the language backbone of a VLM to 3--4 bits changes a small fraction of its answers. Because most yes/no and multiple-choice benchmarks are scored on answers, the natural fidelity metric is the \emph{flip rate}: the fraction of items whose answer no longer matches the FP16 teacher~\citep{dutta2024accuracy}. Flips can also be addressed by keeping some layers in FP16 or by adding a low-rank correction to the quantized weights~\citep{yao2023zeroquantv2,zhang2024lqer}.

\begin{figure}[t]
\centering
\includegraphics[width=0.96\linewidth]{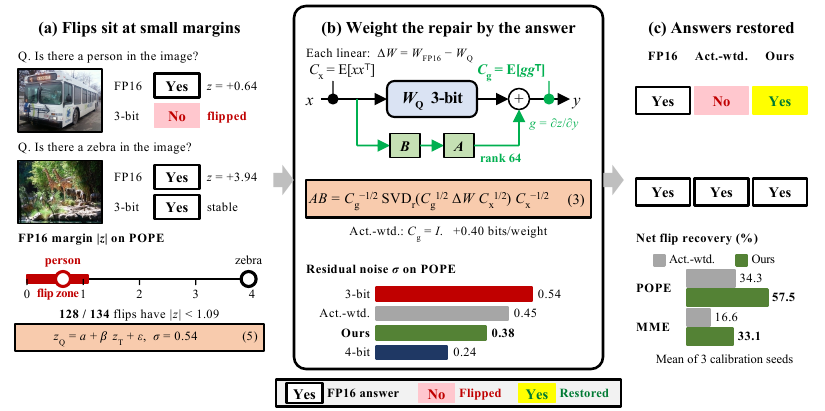}
\caption{\textbf{Overview.} Representative items with the answer margin $\log p(\text{yes})-\log p(\text{no})$ under FP16, 3-bit, the activation-weighted correction and \oqer{}: a low-margin item flips at 3 bits and only \oqer{} restores it, while a high-margin item never crosses zero. Flips concentrate where the teacher margin is small; the correction weights $\Delta W$ by $C_x$ and by the answer-margin gradient moment $C_g$.}
\label{fig:overview}
\end{figure}

\paragraph{Why teacher fidelity.} A quantized model is deployed as a drop-in replacement for its validated FP16 teacher, so agreement with the teacher is the quantity that decides whether behaviour is kept, and it needs no labels. Accuracy aggregates beneficial and harmful answer changes, whereas fidelity directly measures whether the teacher's behaviour is preserved: restoring the teacher also restores its errors, so accuracy can stay within its resampling noise even when many flips are removed (\S\ref{sec:method_results}). We optimise teacher agreement and report standard metrics alongside.

A low-rank correction $M\approx\Delta W=W_T-W_Q$ can repair only part of the quantization error, so it has to choose which error directions to repair. Existing reconstructions choose them by how well the correction reproduces the weights, unweighted~\citep{yao2023zeroquantv2}, or the layer's intermediate activations, weighted by input statistics~\citep{zhang2024lqer,zhang2025qera}. Answers, however, flip mostly where the teacher's answer margin is small (\S\ref{sec:analysis}), so what decides them is how far the remaining error moves the margin, not how large the error is. We therefore add an output-side weight, the second moment $C_g$ of an output gradient (by default, the gradient of the answer margin) at each linear's output, estimated from 200 unlabelled questions. This yields a weighted truncated-SVD correction with the same storage (\S\ref{sec:method}). On LLaVA-1.5-7B at 3 bits it recovers $57.5\%$ / $33.1\%$ of teacher disagreements on POPE / MME against $34.3\%$ / $16.6\%$ for the activation-weighted correction, even though its unweighted weight residual is larger. We then verify the gain with a smaller budget, on other quantizers, models and readouts, and with controls on the output weighting (\S\ref{sec:method_results}).

Our contributions are:
\begin{itemize}
\item \textbf{Output-weighted correction of the quantization residual.} We propose OQER (output-weighted quantization error reconstruction), a training-free correction that spends a limited low-rank budget on the residual of a fixed quantized checkpoint, weighting it by input-activation statistics and by output-gradient statistics that estimate how strongly each output direction moves the answer (\S\ref{sec:method}). \reb{The weighting has precedents (\S2); we study it for quantized VLMs and teacher fidelity.}
\item \textbf{More teacher answers kept at the same or a smaller correction budget.} On LLaVA-1.5-7B, it leaves fewer teacher disagreements on POPE and MME than activation-weighted reconstruction with the same correction storage, and in the tested setting a rank-32 correction, half the extra storage, still exceeds activation-weighted rank 64 (\S\ref{sec:samebudget}).
\item \textbf{Transfer across compression settings, models and readouts.} The gain holds when the correction is added to MBQ and QIG checkpoints, on LLaVA-1.5-13B and Qwen2.5-VL-7B, and for short generated answers scored with the official parsers; we report teacher fidelity and ground-truth accuracy separately, together with where the gain is small (\S\ref{sec:generality}).
\item \textbf{Controlled tests of what the output weighting needs.} A diagonal-versus-full comparison with the same gradient and an eigenvalue-preserving permutation of the output coordinates test the role of output structure and alignment, and several output gradients are shown to work, so we do not claim that the answer margin is required (\rev{\S\ref{sec:structure_ablation}--\ref{sec:fisher}}).
\end{itemize}

\section{Related Work}
\paragraph{Fidelity of compressed models.} Pruning damages uncommon, low-confidence examples most~\citep{hooker2019forget}, and flips were proposed as a compression metric for LLMs~\citep{dutta2024accuracy}. Concurrently, \citet{wu2026whichdecisions} fit the same affine (shrinkage) margin model to 16 text-only LLMs, show that constants borrowed across \emph{models} fail at 3 bits, and find no label-free repair that beats one extra bit. We differ in scope (VLM readouts, transfer across \emph{benchmarks} at fixed model, noise and item$\times$layer controls) and in linking the model to a repair. \citet{saha2026beforetheflip} report that per-question precision selection does not beat shuffled controls in quantized VLMs, consistent with the limited, poorly generalising gains of the layer-restoration rules we tested (Appendix~\ref{app:layer}).

\paragraph{Low-rank compensation of quantization error.} Table~\ref{tab:compare} places our correction among low-rank compensation methods and VLM quantizers.
Representative residual-reconstruction methods choose the correction by how well it reconstructs the weights or the intermediate activations.
LoRC~\citep[AAAI 2024]{yao2023zeroquantv2} takes an unweighted SVD of the quantization error, LQER~\citep[ICML 2024]{zhang2024lqer} scales it by per-channel activation statistics, QERA~\citep[ICLR 2025]{zhang2025qera} and EoRA~\citep[ICLR 2026 workshop]{liu2024eora} give the optimal activation-weighted closed form, and SRR~\citep[ICML 2026]{cho2026srr} splits the rank between keeping a dominant subspace, quantizing the remainder, and reconstructing the rest of the error, so its quantized matrix differs from that of a fixed checkpoint.
None of them weights the output directions of the residual by their effect on the answer; this is the part we add.
\jharxiv{\reb{For LLMs, OBD-LLM (below) does so with the gradient of the language-model loss.}
}

\begin{jharxivblock}
\paragraph{Sensitivity-weighted factorisation.} Parameter- or loss-sensitivity has been used to guide the factorisations of weights. FWSVD~\citep[ICLR 2022]{hsu2022fwsvd} weights a factorisation of the weight by row-wise parameter-Fisher importance (per input channel in our notation), LQ-LoRA~\citep[ICLR 2024]{guo2024lqlora} alternates between quantizing each weight and fitting a Fisher-weighted low-rank approximation of the residual $W-Q$, and then fine-tunes the low-rank part, and LSVD~\citep[NeurIPS 2026]{laser2026} uses a Kronecker-factored, loss-aware weighting of the SVD with rank allocation. Our objective shares this two-sided weighted SVD, and we do not claim the closed form as new. The difference is the setting: we repair the residual of an already quantized checkpoint, without training, as an add-on to any quantizer, and we evaluate agreement with the full-precision teacher. \rev{Compared with FWSVD and LQ-LoRA, we also weight by activation and output-gradient moments rather than parameter Fisher and keep the full output moment.} Applied to $\Delta W$ at fixed rank, an LSVD-style objective differs from \oqer{} only in the gradient used, and Table~\ref{tab:baselines} includes such a control. In our experiments a general output gradient (a whole-prompt language-model loss) is about as effective as the answer margin (Table~\ref{tab:gradsrc}), so the answer margin is one implementation choice. \reb{The closest prior work is OBD-LLM~\citep{li2026obdllm}, which derives the same two-sided whitening for LLM weights and also fits it to the residual of a quantized LLM with the gradient of the next-token loss; our whole-prompt loss arm (Table~\ref{tab:gradsrc}) is its counterpart here. SVDQuant~\citep{li2025svdquant} keeps a low-rank branch before quantizing (Appendix~\ref{app:related_ext}).}
\end{jharxivblock}

\begin{table}[t]
\centering\small
\caption{Design axes. Fixed $W_Q$: a post-hoc correction added to an already quantized checkpoint (SRR changes $W_Q$ by quantizing after preservation; LQ-LoRA alternates quantization and low-rank fitting, then fine-tunes). Input/output: side on which the error is weighted; full: a full output moment rather than a per-channel scale (\oqer{}: full where the output dimension allows, \S\ref{sec:method}). FWSVD and LQ-LoRA weight by parameter Fisher (FWSVD row-wise, i.e.\ per input channel in our $y=Wx$ notation; LQ-LoRA element-wise); \oqer{} weights by activation and output-gradient moments. $^\dagger$A control of this weighting on a fixed $W_Q$ (Table~\ref{tab:baselines}); for FWSVD, LQ-LoRA and LSVD it is inspired by, not identical to, the original weighting. $^\ddagger$Run as a full method (Table~\ref{tab:stdmetrics}).}
\label{tab:compare}
\setlength{\tabcolsep}{5pt}
\begin{tabular}{lccccc}
\toprule
Method (venue) & fixed $W_Q$ & input & output & full & VLM \\
\midrule
\multicolumn{6}{l}{\emph{Low-rank compensation of quantization error}} \\
LoRC (AAAI 2024)$^\dagger$ & \cmark & \xmark & \xmark & \xmark & \xmark \\
LQER (ICML 2024)$^\dagger$ & \cmark & \cmark & \xmark & \xmark & \xmark \\
QERA / EoRA (ICLR 2025 / 2026 W)$^{\dagger}$ & \cmark & \cmark & \xmark & \xmark & \xmark \\
SRR (ICML 2026)$^\ddagger$ & \xmark & \cmark & \xmark & \xmark & \xmark \\
\multicolumn{6}{l}{\emph{Sensitivity-weighted factorisation}} \\
FWSVD (ICLR 2022)$^\dagger$ & \xmark & \cmark & \xmark & \xmark & \xmark \\
LQ-LoRA (ICLR 2024)$^\dagger$ & \xmark & \cmark & \cmark & \xmark & \xmark \\
LSVD (NeurIPS 2026)$^\dagger$ & \xmark & \cmark & \cmark & \cmark & \cmark \\
\multicolumn{6}{l}{\emph{VLM quantizers}} \\
MBQ / QIG (CVPR 2025 / 2026)$^\ddagger$ & \xmark & \cmark & \xmark & \xmark & \cmark \\
\midrule
\textbf{\oqerlab{}} & \cmark & \cmark & \cmark & \cmark & \cmark \\
\bottomrule
\end{tabular}
\end{table}

\paragraph{VLM quantizers and corrections.} Beyond AWQ~\citep[MLSys 2024]{lin2024awq}, GPTQ\rev{ (published as OPTQ)}~\citep[ICLR 2023]{frantar2023optq} and SmoothQuant~\citep[ICML 2023]{xiao2023smoothquant}, MBQ~\citep[CVPR 2025]{li2025mbq} balances vision and language token sensitivities in calibration and QIG~\citep[CVPR 2026]{xiang2026qig} estimates token-level sensitivity using quantization-aware integrated gradients. GRACE~\citep[ICML 2026]{grace2026} combines quantization-aware training with confidence-based distillation. Quant Experts~\citep[CVPR 2026]{jia2026quantexperts} is closest to our setting: it compensates the quantization error of a VLM with a shared low-rank adapter and token-routed low-rank experts built from important channels, that is, it chooses where in the input the error is compensated. Our correction is a single static low-rank term per linear, and the weighting instead chooses which output directions its rank is spent on; the two choices are complementary. These methods decide how the weights are quantized; our correction is applied afterwards to whatever $W_Q$ they produce, and Table~\ref{tab:stdmetrics} adds it to MBQ and QIG checkpoints.

\section{Setup}
\label{sec:setup}
\paragraph{Models and quantization.} LLaVA-1.5-7B and LLaVA-1.5-13B~\citep{liu2024llava15} and Qwen2.5-VL-7B\rev{~\citep{bai2025qwen25vl}}. Unless noted, weights of the language backbone are quantized to 3 bits with AWQ-style activation-aware scaling~\citep{lin2024awq} (group size 128, calibration on 32 held-out COCO\rev{~\citep{lin2014coco}} images with a captioning prompt), simulated by quantize--dequantize so that FP16 and quantized models differ only in the weights (memory with real low-bit kernels: Appendix~\ref{app:latency}). The vision tower and projector stay in FP16 except where stated. \reb{The submitted} experiments run on NVIDIA A100 80GB GPUs (one GPU per run) and one NVIDIA RTX A6000 48GB, with PyTorch 2.1.2 and Transformers 4.45.2 (Qwen2.5-VL: PyTorch 2.6 and Transformers 4.49); \S\ref{sec:method} gives the time needed to build the correction.

\paragraph{Benchmarks and readout.} POPE (adversarial, random and popular splits, 3{,}000 yes/no items each; tables labelled POPE-adversarial use the adversarial split only) and MME (2{,}374 yes/no items over 14 subtasks)~\citep{fu2026mme,li2023pope}; GQA\rev{~\citep{hudson2019gqa}} and ARC\rev{~\citep{clark2018arc}} are used in the margin analysis (Appendix~\ref{app:margin})\reb{, and GQA also in the generated-answer evaluation of Appendix~\ref{app:broader}}. We write $T$ for the FP16 teacher, $Q$ for the quantized model and $H$ for a corrected model. The margin $z$ is the log-probability of the teacher's answer minus that of the strongest other answer at the answer position; the teacher's answer is fixed once for every model, while the strongest other answer is found again in each evaluated model, so a model disagrees with the teacher exactly when its $z<0$ (yes/no and letter readouts). Greedy decoding is used throughout; exact definitions are in Appendix~\ref{app:derivations}. Scoring generated answers with the official lmms-eval parsers instead of the margin gives the same ordering of the corrections on all three backbones (Appendix~\ref{app:gen}).

\paragraph{Fidelity.} A flip is an item on which $Q$ disagrees with $T$. For a correction $H$ we report the net recovery
\begin{equation}
  \Rnet \;=\; \frac{n_{\mathrm{recovered}}-n_{\mathrm{new}}}{n_{\mathrm{flips}}},
  \label{eq:rnet}
\end{equation}
the number of flips that $H$ restores minus the number of new disagreements it creates, divided by the number of flips of $Q$. It can be negative and is not an accuracy gain; since the denominator differs between quantizers, $\Rnet$ values of different quantizers are not a ranking of final quality (equivalent rate form in Appendix~\ref{app:derivations}). Differences between interventions are tested as described in Appendix~\ref{app:stats}. Ground-truth accuracy is reported separately. Calibration and evaluation images are disjoint. \reb{One MME image is an exception (Appendix~\ref{app:guide}).}

\section{Where Answers Flip}
\label{sec:analysis}
\begin{figure}[t]
\centering
\includegraphics[width=0.9\linewidth]{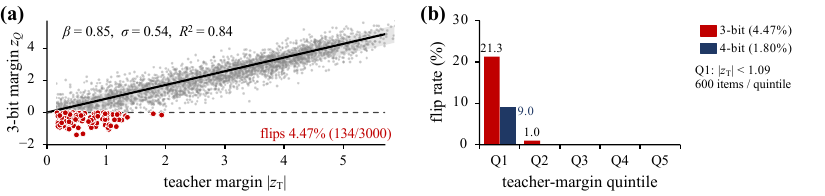}
\caption{\textbf{Flips are sign changes of a shrunk, noisy margin} (LLaVA-1.5-7B, 3-bit, POPE-adversarial). (a) Quantized vs.\ FP16 margin; flips (red) concentrate where $|z_T|$ is small relative to $\sigma$. (b) Flip rate by teacher-margin quintile.}
\label{fig:model}
\end{figure}

Let $z$ be the teacher-oriented answer margin of \S\ref{sec:setup}, so a model disagrees with the teacher exactly when its $z<0$. Quantization keeps a shrunk, noisy copy of the teacher margin (Figure~\ref{fig:model}a), so mainly items whose teacher margin is small cross zero: on POPE, the 3-bit flips fall almost entirely in the lowest teacher-margin quintile (Figure~\ref{fig:model}b). The same relation describes other benchmarks: subtasks with smaller teacher margins flip more, and a fit on one benchmark predicts the flip rate of another (Appendix~\ref{app:margin}, Figure~\ref{fig:signature}). The error that matters for the answers is therefore the part that moves the answer margin, which is small for most items and decisive only near the boundary.

\section{Output-Weighted Low-Rank Correction}
\label{sec:method}
\begin{figure}[t]
\centering
\includegraphics[width=0.96\linewidth]{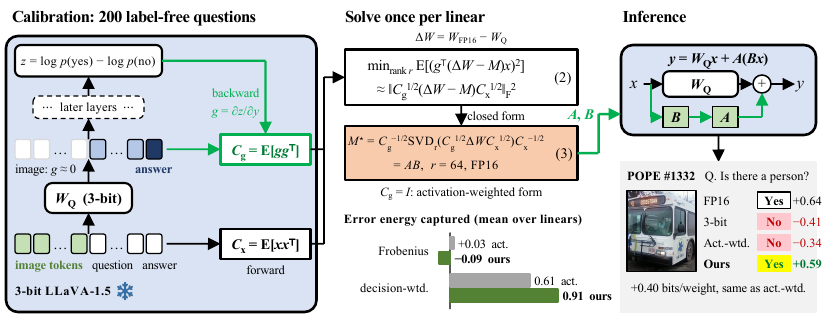}
\caption{\textbf{The correction pipeline.} Statistics are collected once on the frozen quantized model: $C_x$ from forward passes and $C_g$ from one backward pass of the answer margin per calibration question. Each linear's quantization residual $\Delta W$ is then factorised by a weighted truncated SVD into FP16 factors $A,B$, and inference computes $y=W_Qx+A(Bx)$.}
\label{fig:trace}
\end{figure}

\paragraph{Setting.} We correct each linear layer of a fixed quantized backbone by adding a rank-$r$ FP16 term $M$ to $W_Q$ that targets the quantization residual $\Delta W=W_T-W_Q$ (Figure~\ref{fig:trace}). Activation-weighted reconstruction chooses $M$ to minimise the layer's local output error, weighting input directions by their second moment $C_x=\mathbb{E}[xx^\top]$. OQER additionally weights output directions by how strongly they move the answer, through the second moment $C_g=\mathbb{E}[gg^\top]$ of $g=\nabla_y z$, the gradient of the answer margin with respect to the layer output $y$ (other output gradients are compared in \S\ref{sec:fisher}).

\paragraph{What the weighting measures.} After correction, $\Delta W-M$ is the weight error that remains. $C_x$ describes how much of this error shows up on the inputs the layer actually receives, and $C_g$ describes how much the resulting output error moves the answer scalar. To first order, the remaining error changes the answer margin of a question by
\begin{equation*}
  \delta z\;\approx\;\textstyle\sum_t g_t^\top(\Delta W-M)\,x_t ,
\end{equation*}
summed over token positions $t$, so an error direction matters only if it is excited by the inputs and read by the answer.

\paragraph{Objective.} The correction minimises
\begin{equation}
  \min_{\operatorname{rank}(M)\le r}\ \big\|C_g^{1/2}\,(\Delta W - M)\,C_x^{1/2}\big\|_F^2 .
  \label{eq:objective}
\end{equation}
This is a surrogate for the displacement of the answer margin caused by the remaining error, obtained from a first-order expansion around the quantized model. It drops cross-token and cross-layer terms and factorises the joint second moment of $(x,g)$ as $C_x\otimes C_g$ (derivation in Appendix~\ref{app:derivations}). It is not the flip rate itself.

\paragraph{Solution and inference.} For positive definite weights the exact minimiser is the weighted truncated SVD
\begin{equation}
  M^\star = C_g^{-1/2}\,\mathrm{SVD}_r\!\big(C_g^{1/2}\,\Delta W\,C_x^{1/2}\big)\,C_x^{-1/2},
  \label{eq:dec}
\end{equation}
where $\mathrm{SVD}_r$ keeps the top $r$ singular triplets. We store it as $M=AB$ and compute $y=W_Qx+A(Bx)$ at inference. With $C_g=I$ it reduces to the activation-weighted reconstruction, and with $C_g=C_x=I$ to LoRC.

\paragraph{Implementation.} $C_x$ and $C_g$ are collected on the frozen quantized model from 200 unlabelled calibration questions whose images are disjoint from evaluation \reb{(one exception, Appendix~\ref{app:guide})}, using forward hooks and one backward pass of $z$ per question (activation weighting needs the forward passes only, so the calibration compute is not identical, while the correction storage is). Both moments are trace-normalised and lightly ridge-regularised before \eqref{eq:dec} is applied, so the implemented $M$ solves the regularised objective exactly. For the three MLP projections we use a diagonal moment on their large side (the gate/up outputs and the down input); all other moments are full. Rank 64 on all layers adds $+0.395$ bits per quantized weight; collecting the statistics takes about 4 minutes and building the corrections about 20 minutes on one A100. Normalisation, factor shapes and the bit count are given in Appendix~\ref{app:derivations}, and Algorithm~\ref{alg:repair} summarises the whole procedure.

\section{Experiments}
\label{sec:method_results}
\paragraph{Compared methods.} Two kinds of comparison are made. Objective-level controls (Tables~\ref{tab:main}, \ref{tab:baselines} and~\ref{tab:gradsrc}) re-implement every weighting, including an LSVD-inspired one, on the same $\Delta W$, rank, layers, calibration questions and FP16 factors, so that only the weighting differs; iso-bit alternatives spend the same extra bits on an FP16 layer or a finer quantization grid. The full-method comparison (Table~\ref{tab:stdmetrics}, Appendix~\ref{app:pope_acc}) runs MBQ and QIG with their official code and SRR with its official procedure on our quantizer. The exact definition of every compared weighting is in Appendix~\ref{app:baselines}.

\paragraph{Protocol.} LLaVA-1.5-7B, W3 g128 backbone-only, rank 64 on all 32 layers ($+0.395$ bits/weight; 3.55 real bits/weight including group scales and zeros, 3.16 for plain W3), three calibration seeds of 200 COCO questions shared by all corrections; full POPE-adversarial and MME test sets.

\begin{table}[t]
\jharxivon
\centering\small
\caption{Net recovery \eqref{eq:rnet} at rank 64, all layers; mean over three calibration seeds (per-seed counts in Table~\ref{tab:main_seeds}). Gain: pooled over seeds, with the range of the per-seed gains.}
\label{tab:main}
\setlength{\tabcolsep}{5pt}
\begin{tabular}{lcc}
\toprule
Correction & POPE-adversarial $\Rnet$ (\%) & MME $\Rnet$ (\%) \\
\midrule
activation-weighted & 34.3 & 16.6 \\
decision-weighted (\oqer{}) & \textbf{57.5} & \textbf{33.1} \\
\midrule
gain of \oqer{} (per-seed range) & $+23.1^\dagger$ ($+16.4$ to $+26.9$) & $+16.5^\dagger$ ($+14.0$ to $+18.6$) \\
\oqer{} at rank 32 (half correction memory) & 46.0 & 29.6 \\
W4 g128 (4.16 bits), reference & 59.7 & 58.4 \\
\bottomrule
\end{tabular}
\end{table}

\subsection{Does Output Weighting Improve Fidelity at the Same or a Smaller Correction Budget?}
\label{sec:samebudget}\label{sec:budget}
\paragraph{Main result.} At identical rank, memory and calibration questions, output-gradient weighting consistently improves on the activation-weighted correction on both benchmarks and every seed (mean net recovery 57.5\% vs.\ 34.3\% on POPE, 33.1\% vs.\ 16.6\% on MME; Table~\ref{tab:main}; pooled differences $+23.1^\dagger$ and $+16.5^\dagger$). In absolute terms, 57 instead of 88 of the 3{,}000 POPE-adversarial questions still disagree with the teacher, and 187 instead of 233 of the 2{,}374 MME questions; on MME, \oqer{} restores 64 more disagreements than the activation-weighted correction but also breaks 18 more, and has higher point estimates than the tested near-budget alternatives (3.31--3.63 bits/weight), of which a finer group-32 grid is the strongest (Table~\ref{tab:isobit}). The three LLaVA seeds share one evaluation set and are calibration draws, not independent test sets.

\paragraph{Less weight error does not mean more preserved answers.} At the same rank, the corrections order oppositely under the two criteria (seed 0; Table~\ref{tab:energy}). Weight error is measured as the per-linear squared residual normalised by $\|\Delta W\|_F^2$ and averaged over linears. Among these three corrections, the unweighted SVD reduces it the most (by 6.5\%) but recovers the fewest disagreements ($\Rnet$ 15.7\% / $-10.0\%$ on POPE / MME). The activation-weighted correction reduces it by 3.3\% (38.1\% / 15.1\%). With \oqer{} it rises by 9.1\% relative to the uncorrected error, yet \oqer{} recovers the most (54.5\% / 31.9\%). The gain is measured on evaluation images disjoint from the calibration questions \reb{(one MME image excepted, Appendix~\ref{app:guide})}, so it is not an artefact of the weighted objective that \oqer{} minimises by construction.

\paragraph{Half the correction memory.} At rank 32 on all layers, \oqer{} still recovers more than the activation-weighted correction at rank 64 on both benchmarks and on every seed ($+11.7^\dagger$ and $+13.0^\dagger$ net recovery; Table~\ref{tab:main}). A rank sweep on layers 0--11 is in Table~\ref{tab:rank} (Appendix~\ref{app:extra}).

\paragraph{Strength of the correction.} Scaling either correction by $c\in\{0.25,\dots,1\}$ does not close the gap: a held-out dev set selects $c=1$ for both, and at every $c$ \oqer{} has the higher net recovery on both benchmarks and restores more disagreements for the same number of new ones wherever the activation-weighted curve reaches (Appendix~\ref{app:strength}).

\subsection{Does the Correction Transfer across Quantizers, Models and Readouts?}
\label{sec:generality}
\paragraph{Full-method comparison.} Table~\ref{tab:fidelity} treats the correction as an add-on to a quantizer (accuracy and all rows in Table~\ref{tab:stdmetrics}, Appendix~\ref{app:pope_acc}). On AWQ, MBQ and QIG, adding \oqer{} removes the largest share of teacher disagreements at 3.55 bits on both benchmarks, more than the activation-weighted correction on the same quantizer, more than SRR at the same correction storage, and at least as much as a finer QIG grid that uses more bits (Table~\ref{tab:stdmetrics}). All rows share model, prompt, readout and quantized modules; MBQ and QIG run with their official code, and SRR with its official procedure on our quantizer (Appendix~\ref{app:baselines}). Fidelity and ground-truth accuracy differ. POPE answers are binary, so a changed answer on a question the teacher gets wrong always becomes correct; the activation-weighted correction changes more of these and is 0.1--0.2 points more accurate on POPE with MBQ and QIG (not significant), whereas \oqer{} breaks fewer of the teacher's correct answers in every split (Appendix~\ref{app:pope_acc}). MME per-question accuracy is highest with \oqer{} on all three quantizers, significantly so against the activation-weighted correction on QIG. Unlike per-question accuracy, the official MME score (which adds a bonus for answering both questions of an image correctly) does not improve consistently with either correction (Table~\ref{tab:mme_official}; Appendix~\ref{app:mme_official})\reb{; \S\ref{sec:practice} separates the two components of the accuracy change}.

\begin{table}[t]
\centering\small
\caption{\textbf{Teacher fidelity across quantizers}, LLaVA-1.5-7B, W3 g128: teacher disagreement (\%, lower is better) on POPE and MME. Corrections: rank 64 on all layers, mean over three calibration seeds; bits are real bits/weight. Bold: best within each quantizer. Accuracy, F1 and all rows: Table~\ref{tab:stdmetrics} (Appendix~\ref{app:pope_acc}).}
\label{tab:fidelity}
\setlength{\tabcolsep}{4pt}
\begin{tabular}{lc|cc|cc|cc}
\toprule
& & \multicolumn{2}{c|}{AWQ} & \multicolumn{2}{c|}{MBQ} & \multicolumn{2}{c}{QIG} \\
correction & bits/w & POPE & MME & POPE & MME & POPE & MME \\
\midrule
none & 3.16 & 3.84 & 11.75 & 3.42 & 10.66 & 4.47 & 10.95 \\
+ act.-weighted & 3.55 & 2.42 & 9.80 & 2.16 & 9.00 & 2.05 & 10.83 \\
\rowcolor{ours}\textbf{+ \oqerlab{}} & 3.55 & \textbf{1.55} & \textbf{7.86} & \textbf{1.52} & \textbf{7.99} & \textbf{1.50} & \textbf{8.93} \\
\bottomrule
\end{tabular}
\end{table}

\begin{table}[t]
\centering\small
\caption{\textbf{Across backbones}, AWQ-style W3 g128 backbone quantization (other quantizers on LLaVA-1.5-7B: Table~\ref{tab:fidelity}). Bits are real bits/weight; MME accuracy is per question. act.-weighted: activation-weighted reconstruction (QERA/EoRA objective). Corrections: mean over three calibration seeds. Bold: best among the quantized models of each group; gray rows are the FP16 reference, not ranked.}
\label{tab:models}
\setlength{\tabcolsep}{2.8pt}
\begin{tabular}{ll|c|cc|cc|c}
\toprule
& & real & \multicolumn{2}{c|}{teacher disagree.\ \% $\downarrow$} & \multicolumn{2}{c|}{POPE (3 splits)} & MME \\
Backbone & correction & bits/w & POPE & MME & acc & F1 & acc \\
\midrule

\multirow{3}{*}{LLaVA-1.5-7B} & none & 3.16 & 3.84 & 11.75 & 84.66 & 82.70 & 74.98 \\
 & + act.-weighted & 3.55 & 2.42 & 9.80 & 85.46 & 84.01 & 74.96 \\
\rowcolor{ours} & \textbf{+ \oqerlab{}} & 3.55 & \textbf{1.55} & \textbf{7.86} & \textbf{85.55} & \textbf{84.18} & \textbf{75.89} \\
\textcolor{gray}{\textit{\quad FP16 reference}} & \textcolor{gray}{\textit{--}} & \textcolor{gray}{\textit{16}} & \textcolor{gray}{\textit{0}} & \textcolor{gray}{\textit{0}} & \textcolor{gray}{\textit{85.90}} & \textcolor{gray}{\textit{84.59}} & \textcolor{gray}{\textit{78.56}} \\
\midrule
\multirow{3}{*}{LLaVA-1.5-13B} & none & 3.16 & 2.37 & 10.61 & 85.28 & 83.53 & \textbf{76.03} \\
 & + act.-weighted & 3.47 & 2.00 & 8.09 & 85.31 & 83.55 & 75.67 \\
\rowcolor{ours} & \textbf{+ \oqerlab{}} & 3.47 & \textbf{1.68} & \textbf{7.09} & \textbf{85.71} & \textbf{84.09} & 75.60 \\
\textcolor{gray}{\textit{\quad FP16 reference}} & \textcolor{gray}{\textit{--}} & \textcolor{gray}{\textit{16}} & \textcolor{gray}{\textit{0}} & \textcolor{gray}{\textit{0}} & \textcolor{gray}{\textit{85.56}} & \textcolor{gray}{\textit{83.87}} & \textcolor{gray}{\textit{77.46}} \\
\midrule
\multirow{3}{*}{Qwen2.5-VL-7B} & none & 3.16 & 2.70 & 7.46 & 86.44 & 84.73 & 86.02 \\
 & + act.-weighted & 3.55 & 2.54 & 6.54 & 86.30 & 84.51 & 86.68 \\
\rowcolor{ours} & \textbf{+ \oqerlab{}} & 3.55 & \textbf{1.67} & \textbf{6.15} & \textbf{87.28} & \textbf{85.87} & \textbf{87.01} \\
\textcolor{gray}{\textit{\quad FP16 reference}} & \textcolor{gray}{\textit{--}} & \textcolor{gray}{\textit{16}} & \textcolor{gray}{\textit{0}} & \textcolor{gray}{\textit{0}} & \textcolor{gray}{\textit{87.54}} & \textcolor{gray}{\textit{86.22}} & \textcolor{gray}{\textit{87.83}} \\
\bottomrule
\end{tabular}
\end{table}

\paragraph{On a state-of-the-art quantizer.} Net recovery is not comparable across quantizers, so we test the correction within one QIG checkpoint on three seeds (POPE-adversarial and MME; full table in Appendix, Table~\ref{tab:qig_paired}). Pooled over seeds, \oqer{} exceeds the activation-weighted correction by $+12.3^\dagger$ / $+17.3^\dagger$ net recovery, exceeds a finer group-64 grid (3.31 bits/weight) by $+28.2^\dagger$ / $+11.5^\dagger$, and is not separable from a group-32 grid that uses more bits (3.63; $+8.5$ / $+3.5$). On QIG, \oqer{} is ahead in MME accuracy ($+1.14$pp$^\dagger$), while POPE-adversarial F1 does not separate the two corrections ($-0.24$); the gain is mainly a fidelity gain.

\paragraph{Other backbones.} Table~\ref{tab:models} repeats the AWQ-style comparison on LLaVA-1.5-13B and Qwen2.5-VL-7B. On both, \oqer{} leaves the fewest teacher disagreements on POPE and MME and is ahead in POPE accuracy and F1; MME accuracy does not separate the corrections on LLaVA-1.5-13B, and on Qwen2.5-VL-7B the MME difference in net recovery is not significant.

\subsection{Which Aspects of Output Weighting Matter?}
\subsubsection{Output structure}
\label{sec:structure_ablation}
Table~\ref{tab:baselines} holds $W_Q$, rank and calibration questions fixed and varies only the weighting. The unweighted SVD (LoRC), per-channel activation scaling (LQER) and the activation-weighted closed form all recover less than \oqer{} on both benchmarks, as do diagonal output weightings. The full-versus-diagonal contrast is made with the same gradient: with the likelihood gradient, a full $C_g$ recovers roughly three times as much as a diagonal $C_g$ with the same full $C_x$ on POPE and five times as much on MME, so a per-channel output scale does not reproduce the gain. With the answer-margin gradient on three seeds, the diagonal $C_g$ also recovers significantly less than the full one on POPE for LLaVA-1.5-7B and Qwen2.5-VL-7B, and on MME for LLaVA-1.5-7B (Table~\ref{tab:structure_ctl}).

\begin{table}[t]
\centering\small
\caption{\textbf{Weighting comparison} at equal correction storage: same $W_Q$, rank 64 on all layers, same calibration questions (seed 0). $^\dagger$: significant difference.}
\label{tab:baselines}
\setlength{\tabcolsep}{3pt}
\begin{tabular}{lc|cc|cc}
\toprule
& & \multicolumn{2}{c|}{POPE-adversarial} & \multicolumn{2}{c}{MME} \\
Correction (same $W_Q$) & bits & $\Rnet$ & gain of \oqer{} & $\Rnet$ & gain of \oqer{} \\
\midrule
none (3-bit) & 3.16 & 0.0 &  & 0.0 &  \\
LoRC (unweighted) & 3.55 & 15.7 & $+38.8$$^\dagger$ & $-10.0$ & $+41.9$$^\dagger$ \\
LQER (diag.\ $C_x$) & 3.55 & 3.7 & $+50.7$$^\dagger$ & 16.5 & $+15.4$$^\dagger$ \\
Activation-weighted (QERA/EoRA objective) & 3.55 & 38.1 & $+16.4$$^\dagger$ & 15.1 & $+16.8$$^\dagger$ \\
diagonal $C_x$ and $C_g$ (FWSVD/LQ-LoRA-inspired) & 3.55 & 28.4 & $+26.1$$^\dagger$ & 3.9 & $+28.0$$^\dagger$ \\
diagonal $C_g$, full $C_x$ (ablation) & 3.55 & 20.1 & $+34.3$$^\dagger$ & 6.1 & $+25.8$$^\dagger$ \\
LSVD-inspired: last-24-token loss gradient & 3.55 & 46.3 & $+8.2$ & 27.2 & $+4.7$ \\
likelihood-gradient variant & 3.55 & 59.7 & $-5.2$ & 31.9 & $0.0$ \\
\textbf{\oqer{} (ours)} & 3.55 & \textbf{54.5} &  & \textbf{31.9} &  \\
\bottomrule
\end{tabular}
\end{table}

\subsubsection{Output gradient and alignment}
\label{sec:fisher}
\paragraph{Several output gradients are effective.} With $W_Q$, $C_x$, rank and calibration questions fixed, we replace the answer-margin gradient by four other output gradients on three seeds (Table~\ref{tab:gradsrc}): the likelihood of the answer token, the likelihood of the teacher's own generated response (up to eight tokens), a token-averaged language-model loss over the whole prompt, and an LSVD-inspired loss over the last 24 prompt tokens (the window is our choice). Every output gradient improves on activation-only weighting by a wide margin. The answer margin has the highest mean, but its lead over the whole-prompt loss, the answer likelihood and, on POPE, the response likelihood is within resampling noise. The working ingredient is therefore output-gradient weighting of the quantization error, and the answer margin is a good default rather than the only effective choice. Together with the tested diagonal ablation (\S\ref{sec:structure_ablation}) and the permutation control below, this supports retaining output-coordinate structure and alignment. It does not show that the output gradients are equivalent: their order depends on the \rev{setting, for example on the layers corrected and on binary versus multiple-choice readouts (Appendix~\ref{app:gradchoice})}.

\begin{table}[t]
\centering\small
\caption{Structure of the output weighting (answer-margin gradient). Net recovery (\%), mean over three calibration seeds; gain of \oqer{} pooled over seeds, $^\dagger$: significant. Sign control: one fixed random $J$ for all seeds. Act.\ energy: captured share of the activation-weighted error $\|\Delta W C_x^{1/2}\|_F^2$. \rev{POPE: all three splits (Table~\ref{tab:main}: adversarial split only);} activation-weighted and \oqer{} rows are the runs of Table~\ref{tab:models}\rev{, so they differ from Table~\ref{tab:main}}.}
\label{tab:structure_ctl}
\setlength{\tabcolsep}{3pt}
\begin{tabular}{ll|cc|cc|c}
\toprule
& & \multicolumn{2}{c|}{POPE} & \multicolumn{2}{c|}{MME} & act. \\
Model & weighting & $\Rnet$ & gain of \oqer{} & $\Rnet$ & gain of \oqer{} & energy \\
\midrule
\multirow{4}{*}{LLaVA-1.5-7B} & activation-weighted ($C_g=I$) & 37.0 & $+22.7$$^\dagger$ & 16.6 & $+16.5$$^\dagger$ & 0.609 \\
 & diagonal $C_g$ & 25.0 & $+34.8$$^\dagger$ & 0.0 & $+33.1$$^\dagger$ & 0.579 \\
 & sign control $JC_gJ$ & 25.3 & $+34.4$$^\dagger$ & $-5.6$ & $+38.7$$^\dagger$ & 0.539 \\
 & \textbf{\oqer{} (full $C_g$)} & \textbf{59.7} & & \textbf{33.1} & & 0.539 \\
\midrule
\multirow{4}{*}{Qwen2.5-VL-7B} & activation-weighted ($C_g=I$) & 6.0 & $+32.0$$^\dagger$ & 12.2 & $+5.3$ & 0.574 \\
 & diagonal $C_g$ & 11.0 & $+27.0$$^\dagger$ & 17.7 & $-0.2$ & 0.541 \\
 & sign control $JC_gJ$ & 24.1 & $+13.9$$^\dagger$ & 15.4 & $+2.1$ & 0.494 \\
 & \textbf{\oqer{} (full $C_g$)} & \textbf{38.0} & & 17.5 & & 0.495 \\
\bottomrule
\end{tabular}
\end{table}

\paragraph{Output-coordinate alignment matters.} Permuting the output coordinates of $C_g$ ($C_g'=PC_gP^\top$, three fixed permutations) keeps its spectrum but misaligns it with the layer's outputs. Within one run, the three permutations drop net recovery to 7.5--33.6\% (POPE) and 1.4--15.1\% (MME), at or below the activation-weighted correction, and all six differences to \oqer{} are significant (Table~\ref{tab:perm}, Appendix~\ref{app:gradchoice}). With these permutations, keeping the eigenvalue distribution of the output-gradient moment is not enough; its alignment with the output coordinates matters. This does not show that the spectrum is irrelevant, nor that only answer-margin information matters. A permutation also moves which output channels carry weight, so it does not by itself isolate the role of the off-diagonal structure. A sign control does: $JC_gJ$ with a random $J=\mathrm{diag}(\pm1)$ keeps every channel's weight and the eigenvalues and changes only the signs of the off-diagonal entries. On LLaVA-1.5-7B it loses most of the gain on both benchmarks and falls below the activation-weighted correction; on Qwen2.5-VL-7B it loses about a third of the POPE gain, and MME does not resolve structure effects there (Table~\ref{tab:structure_ctl}; details in Appendix~\ref{app:structure}). The alignment of the off-diagonal structure therefore carries information beyond per-channel importance.

\begin{table}[t]
\centering\small
\caption{Output-gradient source for $C_g$ (three-seed mean net recovery; same $W_Q$, $C_x$, rank 64 and questions). Gain of \oqer{} pooled over seeds; $^\dagger$: significant.}
\label{tab:gradsrc}
\begin{tabular}{l|cc|cc}
\toprule
& \multicolumn{2}{c|}{POPE-adversarial} & \multicolumn{2}{c}{MME} \\
$C_g$ from & $\Rnet$ & gain of \oqer{} & $\Rnet$ & gain of \oqer{} \\
\midrule
none (activation-weighted) & 34.3 & $+23.1^\dagger$ & 16.6 & $+16.5^\dagger$ \\
last-24-token LM loss & 45.5 & $+11.9^\dagger$ & 26.3 & $+6.8^\dagger$ \\
whole-prompt LM loss & 52.5 & $+5.0$ & 28.6 & $+4.5$ \\
teacher-response likelihood & 54.0 & $+3.5$ & 28.0 & $+5.1^\dagger$ \\
answer likelihood & 53.7 & $+3.7$ & 30.0 & $+3.1$ \\
\textbf{answer margin (\oqer{})} & \textbf{57.5} & & \textbf{33.1} & \\
\bottomrule
\end{tabular}
\end{table}

\begin{jharxivblock}
\begin{rebblock}
\subsection{What Does the Fidelity Gain Buy in Practice?}
\label{sec:practice}
\paragraph{Fewer broken answers.} On a binary readout every disagreement with the teacher is either a \emph{broken} answer (the teacher is right, the model is not) or a \emph{chance-correct} one (the teacher is wrong, so the changed answer is right), and accuracy equals teacher accuracy plus $(\text{chance-correct}-\text{broken})/N$. In Table~\ref{tab:decomp}, \oqer{} has the fewest broken answers in all six cells. Accuracy moves less than fidelity because 30--44\% of the 3-bit disagreements are chance-correct and restoring the teacher removes part of them. On LLaVA-1.5-13B with MME (109 of 252), accuracy even falls slightly with both corrections although both break fewer correct answers. Against the activation-weighted correction, the accuracy of \oqer{} is significantly higher in three of the six cells and within resampling noise in the others. With generated answers on GQA, TextVQA, ScienceQA-IMG and MMBench, \oqer{} also has the lowest teacher disagreement (12.3\% / 27.1\% / 16.0\% / 30.1\%, against 13.4\% / 28.3\% / 16.1\% / 32.5\% for the activation-weighted correction) and the fewest broken answers, and its accuracy is significantly higher on two of the four (Appendix~\ref{app:broader}).
\end{rebblock}
\end{jharxivblock}

\begin{table}[t]
\jharxivon
\rebcol\centering\small
\rebtab{1}\caption{Broken (teacher correct, model not) and chance-correct (teacher wrong, changed answer correct) answers; the runs of Table~\ref{tab:models}, corrections: three-seed means. $\Delta$acc: \oqer{} minus act.-w.\ (pp); $^\dagger$: significant.}
\label{tab:decomp}
\setlength{\tabcolsep}{3pt}
\resizebox{\linewidth}{!}{%
\begin{tabular}{ll|ccc|ccc|ccc|c}
\toprule
& & \multicolumn{3}{c|}{broken $\downarrow$} & \multicolumn{3}{c|}{chance-correct} & \multicolumn{3}{c|}{accuracy (\%)} & \\
Backbone & benchmark & 3-bit & act.-w. & \oqer{} & 3-bit & act.-w. & \oqer{} & 3-bit & act.-w. & \oqer{} & $\Delta$acc \\
\midrule
LLaVA-1.5-7B & POPE & 229 & 128.7 & \textbf{85.3} & 117 & 89.3 & 54.0 & 84.66 & 85.46 & 85.55 & $+0.09$ \\
 & MME & 182 & 159.0 & \textbf{125.0} & 97 & 73.7 & 61.7 & 74.98 & 74.96 & 75.89 & $+0.93^\dagger$ \\
LLaVA-1.5-13B & POPE & 119 & 100.7 & \textbf{68.7} & 94 & 79.0 & 82.7 & 85.28 & 85.31 & 85.71 & $+0.40^\dagger$ \\
 & MME & 143 & 117.3 & \textbf{106.3} & 109 & 74.7 & 62.0 & 76.03 & 75.67 & 75.60 & $-0.07$ \\
Qwen2.5-VL-7B & POPE & 171 & 170.0 & \textbf{87.3} & 72 & 58.3 & 63.3 & 86.44 & 86.30 & 87.28 & $+0.97^\dagger$ \\
 & MME & 110 & 91.3 & \textbf{82.7} & 67 & 64.0 & 63.3 & 86.02 & 86.68 & 87.01 & $+0.34$ \\
\bottomrule
\end{tabular}}
\end{table}

\begin{jharxivblock}
\begin{rebblock}
\paragraph{Against a higher bit-width, with real kernels.} With real low-bit kernels (Table~\ref{tab:tradeoff}, Appendix~\ref{app:tradeoff}), LLaVA-1.5-7B gives the same answer as in simulation on at least 99.8\% of the questions. The 3-bit model with \oqer{} at rank 64 stores 2.67\,GiB and disagrees with the teacher on 1.88\% (POPE) and 7.83\% (MME) of the questions. The 4-bit model stores 3.14\,GiB, disagrees on 1.80\% and 5.27\%, and with the available kernels decodes faster (102.8 against 164.2\,ms per token). Accuracy is 85.56\% / 76.12\% for the corrected 3-bit model and 85.50\% / 77.17\% for the 4-bit model. If a full extra bit fits the budget, the 4-bit model is therefore the better choice. The correction is for a fixed checkpoint or kernel format and for budgets below one bit, where rank 32 ($+0.20$ bits/weight) leaves 2.59\% / 8.13\% disagreement. Added to the 4-bit model, rank 32 lowers its disagreement to 0.96\% / 3.45\%.
\paragraph{Choosing the configuration.} On 2{,}988 unlabelled held-out COCO questions the answer margin and its likelihood variant tie for the lowest disagreement at rank 64 (1.45\%, against 2.29\% for activation weighting; Table~\ref{tab:devsel}). In an all-layer rank sweep \oqer{} is significantly ahead from rank 8 on POPE-adversarial and from rank 64 on MME (Table~\ref{tab:rank_all}).
The rank was first compared on the test benchmarks, so the held-out check is retrospective (Appendix~\ref{app:selection}).
\end{rebblock}
\end{jharxivblock}

\section{Conclusion}\label{sec:concl}
Spending a limited low-rank correction on the error directions that move the answer, estimated from output-gradient statistics, preserves substantially more of a quantized VLM's teacher answers than activation-weighted reconstruction with the same correction storage and rank, and it still does so with half the extra storage. The gain holds across calibration seeds, quantizers, three backbones and generated answers, although the corrected weights stay further from the teacher in Frobenius norm. In the tested settings, retaining the structure and alignment of the output weighting improves fidelity, and several output gradients are effective, with setting-dependent differences. Limitations, chiefly the single-token readout, the focus on fidelity rather than accuracy and the choice among output gradients, are discussed in Appendix~\ref{sec:limits}.


\section*{Acknowledgments}

This work was partly supported by the KHIDI grant funded by the Korean government (MOHW) [No.RS-2025-02307233, No.RS-2026-25613012], the NRF or IITP grants funded by the Korean government (MSIT) [No.05-26-04-0094, No.RS-2026-25472075, No.RS-2025-02305581, No.RS-2025-25442338, and No.RS-2021-II211343], the ITIP grant funded by the Korean government (MOTIR) [No.RS-2026-25549946], the Research grant from SNU, and the Strategic Hub grant for International Research Collaboration of SNU. 
Kyungsu Kim is affiliated with SNU’s School of Transdisciplinary Innovations, Department of Biomedical Science, Interdisciplinary Program in AI (IPAI) \& Graduate School of AI, Interdisciplinary Program in Bioengineering, Medical Research Center, and AI Institute; and SNU Hospital’s Institutes of Convergence Medicine with Innovative Technology and Healthcare AI Research.

\label{sec:refs}
\bibliography{reference_arxiv}
\bibliographystyle{plainnat}

\clearpage
\appendix

{\huge \centering \bfseries Appendix \par}
\addcontentsline{toc}{section}{Appendix}

\startcontents[appendix]
{\setlength{\cftbeforesecskip}{0.8em}\printcontents[appendix]{}{1}{}}

\clearpage
\raggedbottom
\newif\ifappfloat
\appfloattrue
\makeatletter
\ifappfloat
  \let\app@origtable\table
  \renewcommand{\table}[1][!htbp]{\app@origtable[!htbp]}
  \let\app@origfigure\figure
  \renewcommand{\figure}[1][!htbp]{\app@origfigure[!htbp]}
  \renewcommand{\topfraction}{0.9}
  \renewcommand{\bottomfraction}{0.8}
  \renewcommand{\textfraction}{0.08}
  \renewcommand{\floatpagefraction}{0.8}
  \setcounter{topnumber}{4}\setcounter{bottomnumber}{3}\setcounter{totalnumber}{6}
\fi
\makeatother

\section{Statistical Protocol}
\label{app:stats}
All comparisons between two interventions are paired: both are evaluated on the same items, and uncertainty is estimated by an image-cluster bootstrap (2{,}000 resamples of evaluation images, all questions of a resampled image kept together, 95\% percentile interval). A dagger ($^\dagger$) marks a difference whose interval excludes zero; unmarked differences are within the range expected from resampling and are not claimed as effects. Results pooled over calibration seeds average the per-seed differences on the same resampled images, since the seeds share one evaluation set; the same image resample is applied to every method, and the three POPE splits, which share their 500 images, are resampled jointly. Net recovery is computed on the exact flip set of the quantized model, so for a single seed differences between methods are integer multiples of $1/|\mathcal{D}|$ (and of $1/(3|\mathcal{D}|)$ for three-seed means). \rev{The significance marks $^\dagger$ refer to these intervals.}

\section{Derivations and Implementation Details}
\label{app:derivations}
\begin{algorithm}[H]
\caption{Output-weighted low-rank correction (applied once to a quantized checkpoint; no training, no labels)}
\label{alg:repair}
\small
\begin{tabbing}
\hspace{1.2em}\=\hspace{1.2em}\=\hspace{1.2em}\=\kill
\textbf{Input:} teacher weights $W_T$ and quantized weights $W_Q$ (any quantizer), unlabelled calibration questions $\{(I_i,q_i)\}_{i=1}^{n}$,\\
\> rank $r$, ridge $\lambda=10^{-3}$. \textbf{Output:} factors $(A_\ell,B_\ell)$ for every linear $\ell$ of the language backbone.\\[2pt]
\textbf{1} \> \textbf{Statistics} (on the frozen quantized model): set $C_x^\ell\leftarrow0$, $C_g^\ell\leftarrow0$ for every $\ell$.\\
\textbf{2} \> \textbf{for} $i=1,\dots,n$ \textbf{do}\\
\textbf{3} \> \> forward $(I_i,q_i)$; $z_i\leftarrow\log p(\text{yes})-\log p(\text{no})$ at the answer position\\
\textbf{4} \> \> backward $z_i$; at each linear $\ell$, for every token $t$ with input $x_t$ and output gradient $g_t=\partial z_i/\partial y_t$:\\
\textbf{5} \> \> \> $C_x^\ell\mathrel{+}=x_tx_t^\top$, \quad $C_g^\ell\mathrel{+}=g_tg_t^\top$ \quad (diagonal only for the large MLP sides)\\
\textbf{6} \> \textbf{Correction} for every linear $\ell$:\\
\textbf{7} \> \> $\Delta W\leftarrow W_T-W_Q$; \quad $\widetilde C\leftarrow C/(\operatorname{tr}C/d)+\lambda I$ for $C\in\{C_x^\ell,C_g^\ell\}$\\
\textbf{8} \> \> $S_g\leftarrow\widetilde C_g^{1/2}$, \quad $S_x\leftarrow\widetilde C_x^{1/2}$; \quad $U_r\Sigma_rV_r^\top\leftarrow$ top-$r$ SVD of $S_g\,\Delta W\,S_x$\\
\textbf{9} \> \> $A_\ell\leftarrow S_g^{-1}U_r\Sigma_r^{1/2}$, \quad $B_\ell\leftarrow\Sigma_r^{1/2}V_r^\top S_x^{-1}$ \quad (stored in FP16)\\
\textbf{10} \> \textbf{Inference:} $y=W_Qx+A_\ell(B_\ell x)$ at every linear $\ell$.
\end{tabbing}
\end{algorithm}
Setting $S_g=I$ in line~8 gives the activation-weighted reconstruction; any other output gradient can replace $z_i$ in line~3.

\paragraph{Margins.} For a yes/no item $i$ and model $H$, $u_i^{(H)}=\log p_H(\text{yes}\mid i)-\log p_H(\text{no}\mid i)$, where each side pools the case variants of the answer word by log-sum-exp under the full-vocabulary softmax at the answer position. The orientation $s_i=\operatorname{sign}(u_i^{(T)})$ is taken once from the teacher $T$ and kept for every model, and $z_i^{(H)}=s_iu_i^{(H)}$. Then $z_i^{(T)}>0$ (ties excluded), and, for the two-candidate readout, $H$ disagrees with the teacher if and only if $z_i^{(H)}<0$. Re-orienting each model by its own answer would make every margin positive and hide all flips. The equivalence concerns the yes/no readout; free-form generation can emit other tokens and is checked separately. For multiple-choice and first-token readouts the decision margin is $z_i^{(H)}=\ell_H(t_i)-\max_{c\neq t_i}\ell_H(c)$, with $t_i$ the teacher's choice (ARC: over the choice letters; GQA: the teacher's first generated token, over the full vocabulary) and the rival re-found in $H$, so that any candidate overtaking $t_i$ is a flip. A fixed teacher runner-up is used only inside the nearest-rival weighting of the ScienceQA pilot (\S\ref{sec:fisher}), whose flips are still counted on the full argmax.

\paragraph{Signature fit and flip-rate prediction.} $(a,\beta)$ are ordinary least-squares estimates on teacher-oriented margins and $\sigma$ is the residual standard deviation. A fit on raw margins would have a different intercept, since a raw bias $a_0$ becomes $s_ia_0$ after orientation. Under $\varepsilon\mid z_T\approx\mathcal N(0,\sigma^2)$ the per-item flip probability is \eqref{eq:fliprate}, and the flip rate of a target benchmark with teacher margins $z_{T,1},\dots,z_{T,N}$ is predicted by averaging it with the source-fitted parameters,
\begin{equation*}
  \widehat f_{\mathrm{target}}=\frac1N\sum_{i=1}^{N}\Phi\Big(-\frac{\widehat a+\widehat\beta\,z_{T,i}}{\widehat\sigma}\Big);
\end{equation*} this is how every predicted flip rate in \S\ref{sec:analysis} and Table~\ref{tab:sigma_decomp} is computed. $\sigma$ is a residual statistic of a sample and condition, and the prediction is probabilistic.

\paragraph{Net recovery.} With $|\mathcal D|=fN$, $r_{\mathrm{rec}}=n_{\mathrm{rec}}/(fN)$ and $h_{\mathrm{new}}=n_{\mathrm{new}}/((1-f)N)$, the disagreement rate after the intervention is $f_H=f(1-r_{\mathrm{rec}})+(1-f)h_{\mathrm{new}}$, hence
\begin{equation*}
  \frac{f-f_H}{f}=r_{\mathrm{rec}}-\frac{1-f}{f}h_{\mathrm{new}}=\frac{n_{\mathrm{rec}}-n_{\mathrm{new}}}{|\mathcal D|}=\Rnet .
\end{equation*}
For example, \oqer{} on POPE seed 0 fixes 90 and breaks 17 of $|\mathcal D|=134$: $\Rnet=73/134=54.5\%$.

\paragraph{From weight error to margin displacement.} For a single linear, $\mathbb E\|Ex\|_2^2=\operatorname{tr}(EC_xE^\top)=\|EC_x^{1/2}\|_F^2$ exactly, with the uncentred $C_x=\mathbb E[xx^\top]$. For the margin, we expand around the frozen quantized weights, on which $x$ and $g$ are measured: $z(W_Q+\Delta)\approx z(W_Q)+\sum_{\ell,t}g_{\ell t}^\top\Delta_\ell x_{\ell t}$. Taking $\Delta=W_{\mathrm{FP16}}-W_Q$ for the teacher and $\Delta=M$ for the corrected model gives $\delta z=z^{(T)}-z^{(H)}\approx\sum_{\ell,t}g_{\ell t}^\top E_\ell x_{\ell t}$ with $E_\ell=\Delta W_\ell-M_\ell$. The squared displacement contains cross-token and cross-layer products. The per-linear surrogate keeps only the diagonal terms $\sum_t(g_t^\top Ex_t)^2$ of each linear, which can over- or under-state the true value depending on whether token and layer effects cancel or accumulate. Moments are pooled over tokens, $C_x\propto\sum_{i,t}x_{it}x_{it}^\top$ and $C_g\propto\sum_{i,t}g_{it}g_{it}^\top$ over all positions of all calibration questions (not a per-question average). Their scale is irrelevant after the trace normalisation of \eqref{eq:ridge}.

\paragraph{Kronecker factorisation.} $(g^\top Ex)^2=\operatorname{tr}(E\,xx^\top E^\top gg^\top)$ exactly, so $\mathbb E[(g^\top Ex)^2]$ depends on the joint moment $\mathbb E[(xx^\top)\otimes(gg^\top)]$. Approximating it by $C_x\otimes C_g$ gives $\operatorname{tr}(EC_xE^\top C_g)$, and $\operatorname{tr}(EC_xE^\top C_g)=\|C_g^{1/2}EC_x^{1/2}\|_F^2$ is again exact. This factorised weighting and the corresponding weighted SVD are standard (K-FAC-type factors; LSVD~\citep{laser2026} uses the same closed form with a different gradient).

\paragraph{Closed form, regularisation and memory.} Before the SVD, each moment is trace-normalised and regularised,
\begin{equation}
  \widetilde C=\frac{C}{\operatorname{tr}(C)/d}+\lambda I,\qquad \lambda=10^{-3}
  \label{eq:ridge}
\end{equation}
(for a diagonal moment, the vector of diagonal entries divided by its mean, plus $\lambda$); the 11{,}008-dimensional outputs of the gate/up projections and the input of the down projection use diagonal moments. For positive definite weights, substituting $Z=\widetilde C_g^{1/2}\Delta W\widetilde C_x^{1/2}$ and $N=\widetilde C_g^{1/2}M\widetilde C_x^{1/2}$ preserves rank, so the problem is $\min_{\operatorname{rank}N\le r}\|Z-N\|_F^2$, solved by $N=U_r\Sigma_rV_r^\top$ with minimum $\sum_{j>r}s_j^2(Z)$. The ridge in \eqref{eq:ridge} makes $\widetilde C$ positive definite and also changes the objective; the implemented correction is the exact optimum of the regularised objective with the stated diagonal/full choice (diagonal $C_x$ for the down projection, diagonal $C_g$ for the gate and up projections, full elsewhere). The factors are $A=\widetilde C_g^{-1/2}U_r\Sigma_r^{1/2}$ and $B=\Sigma_r^{1/2}V_r^\top\widetilde C_x^{-1/2}$. For LLaVA-1.5-7B at $r=64$ over the 7 linears of all 32 blocks they add $\sum r(d_{\mathrm{in}}+d_{\mathrm{out}})=159{,}907{,}840$ FP16 parameters to $6{,}476{,}005{,}376$ quantized weights, i.e.\ $16\times159{,}907{,}840/6{,}476{,}005{,}376=0.3951$ bits per quantized LLM weight. The vision tower, projector and embeddings are not in the denominator.

\paragraph{Simulated quantization.} All quantized models in the accuracy and fidelity results are simulated: each weight is quantized and immediately dequantized to FP16, so the results reflect the effect of the weight precision, not of a particular low-bit kernel.
\jharxiv{\reb{The exception is Appendix~\ref{app:tradeoff}, which evaluates real kernels and compares them with this simulation.} Bits per weight are counted analytically, including group scales and zero points and the FP16 factors $A,B$ of the correction.
}
Memory with real low-bit kernels is measured in Appendix~\ref{app:latency}.

\paragraph{Implementation check.} Using the pipeline's own functions on random full and partly diagonal moments, we verified that (i) the weighted residual of the implemented $M$ equals $\sum_{j>r}s_j^2$ to relative precision $10^{-8}$; (ii) the logged decision-weighted energy equals $\sum_{j\le r}s_j^2/\sum_js_j^2$; and (iii) no alternative rank-$r$ correction (activation-weighted, unweighted, built from another $C_g$, or 200 random perturbations of the factors) attains a higher energy under the same matrices.

\paragraph{Margin versus likelihood gradients.} If the likelihood were renormalised over the two answers, $q=e^{\ell_t}/(e^{\ell_t}+e^{\ell_c})=\operatorname{sigmoid}(z)$ and $\nabla_y\log q=(1-q)\nabla_yz$. The directions would coincide, but $C_g^{\mathrm{lik}}=\mathbb E[(1-q)^2g^{\mathrm{m}}g^{\mathrm{m}\top}]$ would reweight items, so the corrections would still differ. Our likelihood variant instead differentiates the full-vocabulary $\log p_v$ of the quantized model's top-1 token, $\nabla_y\log p_v=\nabla_y\ell_v-\sum_wp_w\nabla_y\ell_w$, which is not proportional to the gradient of the raw margin, $\nabla_yu=\nabla_y\ell_{\mathrm{yes}}-\nabla_y\ell_{\mathrm{no}}$ (with $z=su$; the sign $s$ cancels in $gg^\top$), in general. The contrast in \S\ref{sec:fisher} therefore compares both a direction and a weighting difference. Because the target is the model's own prediction rather than a label, we call its moment a Fisher-style factor rather than the true Fisher.

\paragraph{Captured energy.} For a correction $M$ and fixed weights, $\eta(M)=1-\|\widetilde C_g^{1/2}(\Delta W-M)\widetilde C_x^{1/2}\|_F^2/\|\widetilde C_g^{1/2}\Delta W\widetilde C_x^{1/2}\|_F^2$, averaged over linears; with $\widetilde C_g=\widetilde C_x=I$ it is the Frobenius column. Under one common metric, \eqref{eq:dec} built with that metric maximises $\eta$ for every linear, hence also on average. Table~\ref{tab:energy} reports each row under the $\widetilde C_g$ of its own run (margin or likelihood); the likelihood variant's 0.916 is measured under the likelihood $\widetilde C_g$ and is not comparable with \oqer{}'s 0.906. The permuted-$C_g$ energies of \S\ref{sec:fisher} (0.53) are evaluated under the true margin $\widetilde C_g$. A Frobenius value of $-0.091$ means that the per-linear normalised squared residual, averaged over linears, exceeds that of the uncorrected error by 9.1\%.

\section{Memory with Real Low-Bit Kernels}
\label{app:latency}
The accuracy and fidelity results use simulated quantization (Appendix~\ref{app:derivations}).
\reb{Appendix~\ref{app:tradeoff} adds fidelity and accuracy with real kernels.} To measure the memory of a deployed model, we replace every linear of the LLaVA-1.5-7B language backbone by a real GPTQ-format kernel of auto-gptq~0.7.1 with group size 128 and asymmetric zero points, the storage format of our quantizer (CUDA kernel for 3 bits, CUDA and exllamav2 kernels for 4 bits), and store the correction as FP16 factors $A,B$ of rank 64 next to each quantized matrix.
We record the peak allocated memory on one A100-SXM4-80GB while answering one \minor{POPE-style} prompt (607 tokens, 576 of them image tokens) and generating \minor{65} tokens at batch size 1.

\begin{jharxivblock}
Table~\ref{tab:latency} shows that the 3-bit model with the correction needs 4.7\,\minor{GiB}, about a third of the 13.6\,\minor{GiB} of the FP16 model and less than the 4-bit models without correction. The correction itself adds 0.3\,\minor{GiB}, matching its $+0.395$ bits/weight; the activation-weighted correction has the same rank and shapes and therefore the same memory. Computed as a separate, unfused branch $A(Bx)$, the correction also adds 3--7\,ms per decoded token on every kernel, again identically for both corrections; we make no speed claim. \reb{On an RTX A6000 the exllamav2 kernel shows about 11\,ms (Appendix~\ref{app:tradeoff}).}
\begin{table}[H]
\centering\small
\caption{Memory of LLaVA-1.5-7B with real kernels (A100-SXM4-80GB, batch 1): peak allocated memory for one 607-token \minor{POPE-style} prompt and \minor{65} generated tokens. Correction: rank-64 FP16 factors on every language-backbone linear. \reb{Memory is in GiB ($2^{30}$ bytes). The packed weights and the factors hold random values here, which does not change the memory.}}
\label{tab:latency}
\setlength{\tabcolsep}{5pt}
\begin{tabular}{ll|cc}
\toprule
weights (kernel) & correction & bits/w & peak memory (\minor{GiB}) \\
\midrule
FP16 (cuBLAS) & -- & 16 & 13.6 \\
\midrule
W4 g128 (exllamav2) & none & 4.16 & 4.8 \\
 & rank 64 & 4.55 & 5.1 \\
W4 g128 (CUDA) & none & 4.16 & 4.9 \\
 & rank 64 & 4.55 & 5.2 \\
W3 g128 (CUDA) & none & 3.16 & 4.5 \\
 & rank 64 & 3.55 & 4.7 \\
\bottomrule
\end{tabular}
\end{table}
\end{jharxivblock}

\begin{jharxivblock}
\reb{\S\ref{sec:practice} and Appendix~\ref{app:tradeoff} evaluate fidelity, memory and latency of the 3-bit and 4-bit models, with and without the correction, with real kernels in one setting (Table~\ref{tab:tradeoff}).}
\end{jharxivblock}

\section{A Margin Model of Quantization Flips}
\label{app:margin}
Let $z$ denote the teacher-oriented answer margin (\S\ref{sec:setup}). Across 3- and 4-bit quantization, POPE, MME, GQA and ARC and three VLM families, the quantized margin is well described by
\begin{equation}
  z_Q \;=\; a + \beta\, z_T + \varepsilon, \qquad \varepsilon \approx \mathcal{N}(0,\sigma^2),
  \label{eq:model}
\end{equation}
with $R^2$ of 0.68--0.96; the same form was reported concurrently for text-only LLMs by \citet{wu2026whichdecisions}. A flip is a sign change of \eqref{eq:model}. On POPE-adversarial with 3-bit AWQ, the fit gives slope $\beta=0.85$ and residual standard deviation $\sigma=0.54$ (Figure~\ref{fig:model}a). Beyond the correction experiments, this analysis also uses InternVL2.5-8B, GQA testdev (12{,}578 questions; margin on the first generated token, flips counted on the full answer) and ARC-Easy/Challenge (text-only, letter margin).

Fitting \eqref{eq:model} per benchmark and quantizer (Table~\ref{tab:model}; ordinary least squares on teacher-oriented margins, with intercept $a$, slope $\beta$ on the teacher margin, and residual standard deviation $\sigma$; $\beta<1$ means the margin shrinks): Residuals are near-Gaussian (excess kurtosis 0--1.5) with mild heteroscedasticity. The slope $\beta$ is 0.76--0.87 at 3 bits and $\approx 1.0$ at 4 bits; the noise scale $\sigma$ is 0.41--0.60 for 3-bit backbone-only quantization on yes/no readouts, 0.82 when the vision tower is also quantized, and 0.25 at 4 bits. At 2 bits (MME) $\beta=0.09$ and 53\% of answers flip: the teacher margin no longer predicts the quantized margin on this readout.

\begin{table}[H]
\centering\small
\caption{Fit of \eqref{eq:model} and the flip rate it predicts (LLaVA-1.5-7B, backbone only unless noted). Computed from the evaluation-harness margins used for the signature analysis, which differ slightly from the readout of the correction experiments (e.g.\ POPE W3 flips 4.63\% here vs.\ 4.47\% in \S\ref{sec:method_results}; W4 2.07\% vs.\ 1.80\%).}
\label{tab:model}
\begin{tabular}{llccccc}
\toprule
Benchmark & Quantizer & $\beta$ & $\sigma$ & $R^2$ & Flip obs. & Flip pred. \\
\midrule
POPE-adv & W3 g128 & 0.855 & 0.536 & 0.84 & 4.63 & 4.42 \\
POPE-adv & W3 g64  & 0.832 & 0.413 & 0.89 & 3.30 & 3.92 \\
POPE-adv & W3 g128 + vision & 0.822 & 0.823 & 0.68 & 8.40 & 8.14 \\
POPE-adv & W4 g128 & 1.015 & 0.253 & 0.96 & 2.07 & 1.73 \\
MME      & W3 g128 & 0.762 & 0.605 & 0.72 & 11.72 & 13.67 \\
MME      & W2 g128 & 0.092 & 2.34 & 0.00 & 52.9 & 52.0 \\
GQA      & W3 g128 & 0.866 & 0.713 & 0.81 & 15.97 & 16.94 \\
\bottomrule
\end{tabular}
\end{table}

\paragraph{One signature across benchmarks.} Assuming the residual is conditionally Gaussian with constant variance, the flip risk of an item follows from its teacher margin,
\begin{figure}[H]
\centering
\includegraphics[width=0.96\linewidth]{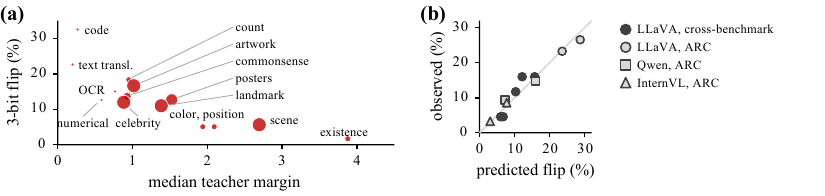}
\caption{\textbf{One signature across benchmarks} (LLaVA-1.5-7B, 3-bit). (a) MME subtasks: median teacher margin vs.\ flip rate. (b) Predicted vs.\ observed cross-benchmark flip rate (harness margins, 139 POPE flips vs.\ 134 in Figure~\ref{fig:model}).}
\label{fig:signature}
\end{figure}
\begin{equation}
  P(\text{flip}\mid z_T)\;\approx\;\Phi\Big(-\frac{a+\beta z_T}{\sigma}\Big).
  \label{eq:fliprate}
\end{equation}
We fit $a,\beta,\sigma$ on a source benchmark and average these probabilities over the target benchmark's teacher margins (Appendix~\ref{app:derivations}). The mild heteroscedasticity limits this assumption, and a high $R^2$, which large margins dominate, does not by itself guarantee accurate prediction near the boundary. Applied across benchmarks, this predicts the flip rate from the target's teacher margins: POPE$\rightarrow$MME 10.3\% (observed 11.7), MME$\rightarrow$POPE 6.1\% (4.6), MME$\rightarrow$GQA 15.8\% (16.0; Figure~\ref{fig:signature}b); on ARC with three families and three quantizers all 14 cross-task predictions are within 3.7pp, where transferring the flip rate directly errs by up to 15pp. The parameters' absolute scale depends on the readout, so what we observe is that the fitted parameters transfer across the benchmarks tested for a fixed model and readout, not that they are invariant in general.

\paragraph{Structured, not isotropic, error.} Gaussian noise with the same per-linear RMS as the 3-bit error yields $\beta=0.09$ and 42--49\% flips on POPE, against $0.85$ and 4.5\% for quantization: consistent with quantization error concentrating in low-activation directions. Further structure checks (residual correlation across quantized models) are in Appendix~\ref{app:layer} (Figure~\ref{fig:structure}).

\section{Error Structure and Layer Restoration}
\label{app:layer}
\begin{figure}[H]
\centering
\includegraphics[width=0.96\linewidth]{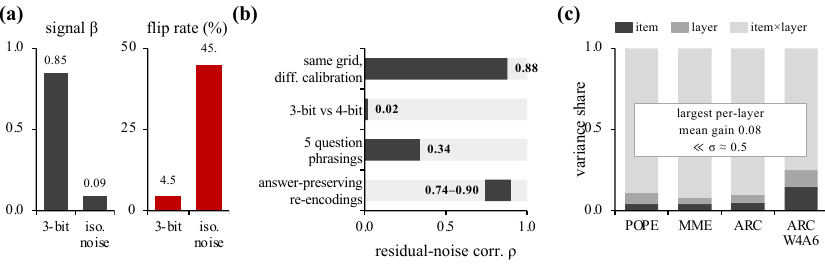}
\caption{\textbf{Quantization error is structured.} (a) Isotropic noise of equal energy: $\beta=0.09$, 45\% flips, vs.\ $0.85$, 4.5\% for quantization. (b) Residual correlation across quantized models. (c) Item$\times$layer restoration: interaction holds 75--92\% of variance; the largest per-layer gain (0.08) is far below $\sigma$.}
\label{fig:structure}
\end{figure}

This analysis explains why we correct every layer at one rank instead of selecting layers, but the method does not depend on it. The model residual $\varepsilon$ is correlated at $\rho=0.88$ across independently calibrated 3-bit models and at $\rho\approx0$ between 3- and 4-bit, consistent with a residual set by the rounding grid rather than by the calibration data (Figure~\ref{fig:structure}b).

Keeping layers in FP16 recovers flips but re-draws part of the noise for every item, so it also creates new disagreements. Restoring the four layers with the highest single-layer restoration counts recovers about half of the flips on POPE and MME but gives $\Rnet=+23.1$ and $+24.7$ (and only $+10.6$ and $+11.3$ on images disjoint from the selection), because new disagreements offset 53--76\% of the recoveries. Per-item effects add up across layers ($r\ge0.99$) but are dominated by item$\times$layer interaction (75--92\% of variance), and the largest per-layer mean gain is $0.08$ against $\sigma\approx0.5$. With the samples and selection rules we tested, selection gains did not generalise well to held-out images. A large interaction share does not exclude structure that another selection rule could exploit, so we do not claim that layer selection cannot work.

\section{Compared Methods in Detail}
\label{app:baselines}
All low-rank baselines are applied to the same quantization error $\Delta W$ with the same rank, layers, calibration questions and FP16 factors, so that only the weighting differs: LoRC (unweighted), LQER (per-channel activation scaling), the activation-weighted closed form shared by QERA and EoRA, diagonal-moment weightings inspired by FWSVD and LQ-LoRA (diagonal $C_x$ and $C_g$, and diagonal $C_g$ with full $C_x$; both use the likelihood gradient of \S\ref{sec:fisher}), an LSVD-inspired control that differs from \oqer{} only in using a token-averaged loss gradient, the answer-likelihood variant (full-vocabulary log-likelihood of the quantized model's top-1 token), and \oqer{}. Iso-bit alternatives spend the same $+0.40$ bits/weight differently: one FP16 layer (chosen by single-layer restoration count or by position), or a finer AWQ group size (64 or 32). Reference points are 3-bit and 4-bit without correction. Tables~\ref{tab:main}, \ref{tab:baselines} and~\ref{tab:gradsrc} are objective-level controls: every weighting, including the LSVD-inspired one, is re-implemented on the same $\Delta W$, rank and calibration questions. Table~\ref{tab:stdmetrics} is a full-method comparison in which MBQ and QIG run with their official code. SRR follows its official procedure (rank split $k^\star$, Cholesky scaling of $C_x$, and one joint rank-64 refit of the preserved part and the quantization error, as in the official implementation) with our AWQ-style 3-bit quantizer applied to the residual weight, so that all rows share the quantizer; Table~\ref{tab:stdmetrics_full} also lists a split-refit variant that fits only the quantization error with rank $64-k^\star$.

\section{Per-Seed Results, Rank Sweep and Iso-Bit Alternatives}
\label{app:extra}
\paragraph{Relation to 4-bit.} For calibration seed 0, at 3.55 real bits/weight (4-bit: 4.16) the corrected model is not separable from 4-bit on POPE-adversarial (disagreement 2.03\% vs.\ 1.80\%) and clearly below it on MME ($-26.5$pp net recovery).
\jharxiv{\reb{Both models are compared with real kernels, including memory and latency, in Table~\ref{tab:tradeoff}.}
}

Table~\ref{tab:main_seeds} gives the per-seed counts behind Table~\ref{tab:main}.
\begin{table}[H]
\centering\small
\caption{Per-seed counts for Table~\ref{tab:main}: net recovery \eqref{eq:rnet} at rank 64, all layers, three calibration seeds (counts out of 134 POPE / 279 MME flips). Decision-weighted = margin gradient (\oqer{}). rec/new: flips restored / new disagreements created; $\Delta$GT: change in ground-truth accuracy relative to the uncorrected 3-bit model (pp).}
\label{tab:main_seeds}
\resizebox{\linewidth}{!}{%
\begin{tabular}{llcccccc}
\toprule
& & \multicolumn{3}{c}{POPE-adversarial} & \multicolumn{3}{c}{MME} \\
\cmidrule(lr){3-5}\cmidrule(lr){6-8}
Seed & Correction & rec/new & $\Rnet$ (\%) & $\Delta$GT & rec/new & $\Rnet$ (\%) & $\Delta$GT \\
\midrule
0 & activation-weighted & 68/17 & 38.1 & +0.23 & 103/61 & 15.1 & +0.08 \\
0 & decision-weighted   & 90/17 & 54.5 & +0.43 & 184/95 & 31.9 & +0.97 \\
1 & activation-weighted & 77/33 & 32.8 & +0.20 & 105/55 & 17.9 & $-$0.51 \\
1 & decision-weighted   & 101/21 & 59.7 & +0.33 & 162/60 & 36.6 & +1.26 \\
2 & activation-weighted & 69/26 & 32.1 & +0.23 & 105/58 & 16.8 & +0.38 \\
2 & decision-weighted   & 104/26 & 58.2 & +0.27 & 159/73 & 30.8 & +0.51 \\
\midrule
mean & activation-weighted & & 34.3 & & & 16.6 & \\
mean & decision-weighted & & \textbf{57.5} & & & \textbf{33.1} & \\
\midrule
\multicolumn{2}{l}{gain of \oqer{} over activation-weighted, seed 0} & \multicolumn{3}{c}{$+16.4$$^\dagger$} & \multicolumn{3}{c}{$+16.8$$^\dagger$} \\
\multicolumn{2}{l}{W4 g128 (4.16 bits), reference} & 109/29 & 59.7 & +0.33 & 225/62 & 58.4 & +2.23 \\
\bottomrule
\end{tabular}}
\end{table}

Table~\ref{tab:rank} varies the rank of the correction on layers 0--11, for the activation-weighted correction, \oqer{} and the likelihood-gradient variant. \reb{An all-layer sweep on three seeds is in Table~\ref{tab:rank_all} (Appendix~\ref{app:selection}).}
\begin{table}[H]
\centering\small
\caption{Rank sweep on layers 0--11 (seed 0): net recovery (\%) and paired gradient- minus activation-weighted difference. Last three rows: likelihood-gradient variant. $r$: rank of the correction; act.-w.: activation-weighted; diff: OQER minus act.-w.\ (pp), $^\dagger$ significant.}
\label{tab:rank}
\resizebox{\linewidth}{!}{%
\begin{tabular}{lcccc|cccc}
\toprule
& \multicolumn{4}{c|}{POPE-adversarial} & \multicolumn{4}{c}{MME} \\
$r$ & LoRC & act.-w. & OQER (ours) & diff & LoRC & act.-w. & OQER (ours) & diff \\
\midrule
8  & 0.0 & 11.9 & 1.5 & $-10.4$ & 0.7 & 3.9 & 12.5 & $+8.6$$^\dagger$ \\
32 & 3.0 & 17.9 & 23.9 & $+6.0$ & 8.6 & 14.0 & 25.4 & $+11.5$$^\dagger$ \\
64 & 6.0 & 17.2 & 38.1 & $+20.9$$^\dagger$ & 9.0 & 16.8 & 32.3 & $+15.4$$^\dagger$ \\
8 (lik.-grad.) & 0.0 & 11.9 & 3.0 & $-9.0$ & 0.7 & 3.9 & 16.1 & $+12.2$$^\dagger$ \\
32 (lik.-grad.) & 3.0 & 17.9 & 18.7 & $+0.7$ & 8.6 & 14.0 & 22.6 & $+8.6$$^\dagger$ \\
64 (lik.-grad.) & 6.0 & 17.2 & 31.3 & $+14.2$$^\dagger$ & 9.0 & 16.8 & 18.3 & $+1.4$ \\
\bottomrule
\end{tabular}}
\end{table}

Table~\ref{tab:isobit} spends the extra bits on alternatives to a correction: keeping one layer in FP16 or quantizing with a finer grid.
\begin{table}[H]
\centering\small
\caption{Iso-bit alternatives on the same 3-bit model (seed 0): net recovery, residual scale $\sigma$, and paired gain of \oqer{}. Bits are real bits/weight including group scales and zeros. ``One FP16 layer, L$k$'': layer $k$ is kept in FP16 and the others stay at 3 bits; $\sigma$: residual standard deviation of \eqref{eq:model}; gain of \oqer{}: net recovery of \oqer{} minus that of the alternative (pp), $^\dagger$ significant.}
\label{tab:isobit}
\setlength{\tabcolsep}{3pt}
\begin{tabular}{lc|ccc|ccc}
\toprule
& & \multicolumn{3}{c|}{POPE-adversarial} & \multicolumn{3}{c}{MME} \\
Alternative & bits & $\Rnet$ & $\sigma$ & gain of \oqer{} & $\Rnet$ & $\sigma$ & gain of \oqer{} \\
\midrule
one FP16 layer, L11 & 3.56 & 12.7 & 0.500 & $+41.8$$^\dagger$ & 4.3 & 0.573 & $+27.6$$^\dagger$ \\
one FP16 layer, L10 & 3.56 & 0.7 & 0.533 & $+53.7$$^\dagger$ & 13.3 & 0.554 & $+18.6$$^\dagger$ \\
one FP16 layer, L0 & 3.56 & 1.5 & 0.536 & $+53.0$$^\dagger$ & 4.3 & 0.590 & $+27.6$$^\dagger$ \\
3-bit, group 32 & 3.63 & 43.3 & 0.377 & $+11.2$ & 13.3 & 0.528 & $+18.6$$^\dagger$ \\
3-bit, group 64 & 3.31 & 25.4 & 0.413 & $+29.1$$^\dagger$ & 6.8 & 0.593 & $+25.1$$^\dagger$ \\
4-bit & 4.16 & 59.7 & 0.244 & $-5.2$ & 58.4 & 0.268 & $-26.5$$^\dagger$ \\
\bottomrule
\end{tabular}
\end{table}

\section{Correction Strength}
\label{app:strength}
A stronger correction restores more disagreements but also creates new ones, so a gain could come from strength rather than direction. We therefore scale both corrections, $W_Q+cM$ with $c\in\{0.25,0.5,0.75,1\}$. The strength was chosen per method, before testing, on 3{,}000 held-out COCO questions: both select $c=1$ (dev disagreement 2.23\% for the activation-weighted correction and 1.63\% for \oqer{}), so the comparison at the selected strength is the one of Table~\ref{tab:main}. Table~\ref{tab:strength} gives the full curve. At every $c$, \oqer{} has the higher net recovery on both benchmarks. On POPE, \oqer{} also restores more than the activation-weighted correction at the same number of new disagreements at every $c$, interpolating the latter's curve. On MME the same holds for $c\le0.75$; at $c=1$ \oqer{} creates 76 new disagreements, more than the activation-weighted correction does at any strength (at most 58), so the two curves cannot be compared at that point. \oqer{} at $c=0.75$ restores more (144 vs.\ 104) and creates fewer new disagreements (50 vs.\ 58) than the activation-weighted correction at $c=1$.
\begin{table}[H]
\centering\small
\caption{Correction strength $W_Q+cM$ (AWQ-style W3, rank 64, mean over three calibration seeds). Restored: disagreements of the 3-bit model (346 POPE, 279 MME) that now match the teacher; new: teacher-agreeing answers that now differ; $\Rnet=100\,(\text{restored}-\text{new})/|\mathcal D|$. $c=1$ is the full correction, which the held-out COCO dev set selects for both methods.}
\label{tab:strength}
\setlength{\tabcolsep}{4pt}
\begin{tabular}{lc|ccc|ccc}
\toprule
& & \multicolumn{3}{c|}{POPE} & \multicolumn{3}{c}{MME} \\
correction & $c$ & restored & new & $\Rnet$ & restored & new & $\Rnet$ \\
\midrule
\multirow{4}{*}{activation-weighted} & 0.25 & 57.7 & 5.3 & 15.1 & 36.7 & 10.3 & 9.4 \\
 & 0.5 & 111.7 & 15.0 & 27.9 & 60.3 & 22.0 & 13.7 \\
 & 0.75 & 151.7 & 28.0 & 35.7 & 87.0 & 40.0 & 16.8 \\
 & 1 & 185.3 & 57.3 & 37.0 & 104.3 & 58.0 & 16.6 \\
\midrule
\rowcolor{ours}\multirow{4}{*}{\textbf{\oqerlab{}}} & 0.25 & 81.7 & 4.3 & 22.4 & 53.0 & 12.7 & 14.5 \\
\rowcolor{ours} & 0.5 & 148.0 & 12.0 & 39.3 & 106.7 & 29.7 & 27.6 \\
\rowcolor{ours} & 0.75 & 207.0 & 25.3 & 52.5 & 143.7 & 50.3 & 33.5 \\
\rowcolor{ours} & 1 & 254.3 & 47.7 & 59.7 & 168.3 & 76.0 & 33.1 \\
\bottomrule
\end{tabular}
\end{table}

\section{Choice of Output Gradient: Details}
\label{app:gradchoice}
Permutation control (seed 0, registered before running): $C_g'=PC_gP^\top$ with three fixed random permutations $P$ of the output coordinates, the same $W_Q$, $C_x$, rank 64 and statistics as \oqer{}. Table~\ref{tab:perm} gives each arm. In this run \oqer{} reaches 55.2\% / 30.8\% (POPE / MME; the separate seed-0 run of Table~\ref{tab:main_seeds} gives 54.5\% / 31.9\%), and the decision-weighted energy falls from 0.91 to 0.53 under permutation.
\begin{table}[H]
\centering\small
\caption{Permuted output weighting (seed 0). Net recovery (\%); gain of \oqer{} in the same run, $^\dagger$: significant. The activation-weighted row is the seed-0 run of Table~\ref{tab:main}.}
\label{tab:perm}
\setlength{\tabcolsep}{4pt}
\begin{tabular}{l|cc|cc}
\toprule
& \multicolumn{2}{c|}{POPE-adversarial} & \multicolumn{2}{c}{MME} \\
weighting & $\Rnet$ & gain of \oqer{} & $\Rnet$ & gain of \oqer{} \\
\midrule
activation-weighted ($C_g=I$) & 38.1 & & 15.1 & \\
permuted $C_g$, $P_1$ & 33.6 & $+21.6$$^\dagger$ & 11.1 & $+19.7$$^\dagger$ \\
permuted $C_g$, $P_2$ & 31.3 & $+23.9$$^\dagger$ & 1.4 & $+29.4$$^\dagger$ \\
permuted $C_g$, $P_3$ & 7.5 & $+47.8$$^\dagger$ & 15.1 & $+15.8$$^\dagger$ \\
\rowcolor{ours}\textbf{OQER (ours, same run)} & \textbf{55.2} & & \textbf{30.8} & \\
\bottomrule
\end{tabular}
\end{table}

\begin{jharxivblock}
The answer-likelihood variant ties with the margin on seed 0 but is significantly behind on seed 1 (Table~\ref{tab:lik_seeds}) and on layers 0--11 (Table~\ref{tab:rank}). On 512 ScienceQA multiple-choice questions the order reverses: a likelihood weighting (teacher's choice, softmax renormalised over the choice letters) is ahead of a nearest-rival margin weighting (teacher's choice minus the teacher's fixed runner-up; flips still counted on the full argmax), $43.2\%$ vs.\ $32.6\%$ ($-10.5$pp$^\dagger$; activation-only $24.2\%$). The yes/no likelihood variant differentiates the full-vocabulary log-likelihood of the quantized model's own top-1 token; its gradient is not proportional to the margin gradient, so the comparison mixes gradient direction and item weighting (Appendix~\ref{app:derivations}). \reb{Appendix~\ref{app:selection} selects the gradient and the rank on held-out data and discusses multiple-choice readouts, which Table~\ref{tab:multichoice} evaluates on two full benchmarks.}
\begin{table}[H]
\centering\small
\caption{Likelihood-gradient variant on the three calibration seeds of Table~\ref{tab:main} (rank 64, all layers). rec/new: flips restored / new disagreements; $\Delta$GT: change in ground-truth accuracy relative to the uncorrected 3-bit model (pp).}
\label{tab:lik_seeds}
\begin{tabular}{lcccccc}
\toprule
& \multicolumn{3}{c}{POPE-adversarial} & \multicolumn{3}{c}{MME} \\
Seed & rec/new & $\Rnet$ & $\Delta$GT & rec/new & $\Rnet$ & $\Delta$GT \\
\midrule
0 & 98/18 & 59.7 & +0.07 & 162/73 & 31.9 & +0.63 \\
1 & 93/25 & 50.7 & $-$0.07 & 161/86 & 26.9 & +0.46 \\
2 & 95/27 & 50.7 & $-$0.07 & 151/64 & 31.2 & +0.38 \\
mean & & 53.7 & & & 30.0 & \\
\bottomrule
\end{tabular}
\end{table}
\end{jharxivblock}

\section{Generated Answers Scored with the Official Parsers}
\label{app:gen}
The margin readout decides between the two answer tokens; Table~\ref{tab:gen} instead lets each model generate up to eight tokens and scores the text with the official parsers. The ordering is unchanged. On all three backbones, \oqer{} has the fewest disagreements with the teacher and changes the fewest teacher-correct answers on both benchmarks. On LLaVA-1.5-7B and Qwen2.5-VL-7B it also has the highest accuracy; on LLaVA-1.5-13B the accuracies of the three quantized models lie within 0.25 points of each other.
\begin{table}[H]
\centering\small
\caption{Generated answers (greedy, at most 8 tokens; official POPE and MME parsers), AWQ-style W3, seed 0; the teacher is the FP16 model of each backbone. Teacher-right broken: share of items the FP16 model answers correctly that the compressed model gets wrong. Bold: best among the quantized models of each backbone; gray rows are the FP16 reference, not ranked.}
\label{tab:gen}
\setlength{\tabcolsep}{3pt}
\begin{tabular}{l|c|ccc|c|ccc}
\toprule
& real & \multicolumn{4}{c|}{POPE} & \multicolumn{3}{c}{MME} \\
correction & bits/w & disagree. & acc & F1 & T-right broken & disagree. & acc & T-right broken \\
\midrule
\multicolumn{9}{l}{\emph{LLaVA-1.5-7B}} \\
\textcolor{gray}{\textit{FP16 reference}} & \textcolor{gray}{\textit{16}} & \textcolor{gray}{\textit{0}} & \textcolor{gray}{\textit{85.92}} & \textcolor{gray}{\textit{84.63}} & \textcolor{gray}{\textit{0}} & \textcolor{gray}{\textit{0}} & \textcolor{gray}{\textit{78.56}} & \textcolor{gray}{\textit{0}} \\
none & 3.16 & 3.96 & 84.59 & 82.61 & 3.08 & 11.92 & 74.98 & 9.81 \\
+ activation-weighted & 3.55 & 2.36 & 85.46 & 83.94 & 1.64 & 10.15 & 74.89 & 8.74 \\
\rowcolor{ours} + \oqerlab{} & 3.55 & \textbf{1.67} & \textbf{85.63} & \textbf{84.22} & \textbf{1.14} & \textbf{8.30} & \textbf{75.99} & \textbf{6.86} \\
\midrule
\multicolumn{9}{l}{\emph{LLaVA-1.5-13B}} \\
\textcolor{gray}{\textit{FP16 reference}} & \textcolor{gray}{\textit{16}} & \textcolor{gray}{\textit{0}} & \textcolor{gray}{\textit{85.57}} & \textcolor{gray}{\textit{83.89}} & \textcolor{gray}{\textit{0}} & \textcolor{gray}{\textit{0}} & \textcolor{gray}{\textit{77.17}} & \textcolor{gray}{\textit{0}} \\
none & 3.16 & 2.36 & 85.28 & 83.53 & 1.55 & 11.67 & \textbf{75.53} & 8.41 \\
+ activation-weighted & 3.47 & 1.88 & \textbf{85.49} & \textbf{83.79} & 1.14 & 9.10 & 75.44 & 6.82 \\
\rowcolor{ours} + \oqerlab{} & 3.47 & \textbf{1.71} & 85.43 & 83.69 & \textbf{1.08} & \textbf{7.75} & 75.36 & \textbf{6.06} \\
\midrule
\multicolumn{9}{l}{\emph{Qwen2.5-VL-7B}} \\
\textcolor{gray}{\textit{FP16 reference}} & \textcolor{gray}{\textit{16}} & \textcolor{gray}{\textit{0}} & \textcolor{gray}{\textit{87.54}} & \textcolor{gray}{\textit{86.22}} & \textcolor{gray}{\textit{0}} & \textcolor{gray}{\textit{0}} & \textcolor{gray}{\textit{87.24}} & \textcolor{gray}{\textit{0}} \\
none & 3.16 & 2.67 & 86.43 & 84.72 & 2.16 & 8.80 & 85.38 & 5.79 \\
+ activation-weighted & 3.55 & 2.50 & 86.18 & 84.35 & 2.21 & 7.33 & 86.44 & 4.59 \\
\rowcolor{ours} + \oqerlab{} & 3.55 & \textbf{1.72} & \textbf{87.24} & \textbf{85.82} & \textbf{1.15} & \textbf{6.91} & \textbf{86.82} & \textbf{4.10} \\
\bottomrule
\end{tabular}
\end{table}

\section{Structure Controls with the Answer-Margin Gradient}
\label{app:structure}
Table~\ref{tab:structure_ctl} varies only the structure of the margin-gradient moment $C_g$, with $W_Q$, $C_x$, rank 64 on all layers and calibration questions fixed, on three seeds. The diagonal control keeps only $\mathrm{diag}(C_g)$, that is, the weight of every output channel. The sign control uses $JC_gJ$ with one fixed random $J=\mathrm{diag}(\pm1)$, the same mask for all three seeds (a single sign draw, not three): it keeps the diagonal, the eigenvalues and the trace of $C_g$ and changes only the signs of its off-diagonal entries (the gate and up projections, whose $C_g$ is diagonal, are unchanged). On LLaVA-1.5-7B both controls lose most of the gain on both benchmarks and fall below the activation-weighted correction. On Qwen2.5-VL-7B the sign control keeps about two thirds of the POPE recovery and the diagonal control less than a third; on MME no structure effect is resolvable, and there \oqer{} is not significantly ahead of the activation-weighted correction either. The last column shows that the activation-weighted correction removes more of the activation-weighted error than \oqer{} on both models, while preserving fewer answers.

\section{Full-Method Comparison across Quantizers and POPE Accuracy}
\label{app:pope_acc}
Table~\ref{tab:stdmetrics} adds the correction to three 3-bit quantizers of LLaVA-1.5-7B and compares it with the activation-weighted correction on the same quantizer, with SRR at the same correction storage and with a finer QIG grid that uses more bits. On every quantizer \oqer{} has the lowest teacher disagreement on both benchmarks and the highest MME per-question accuracy. On POPE with MBQ and QIG, the activation-weighted correction is 0.1--0.2 points more accurate (95\% image-cluster intervals include zero). POPE answers are binary, so any change on a question the teacher answers wrongly makes it correct; the activation-weighted correction changes more of these answers, while \oqer{} changes fewer of the teacher's correct answers in every split (Table~\ref{tab:pope_acc}).

\begin{table}[H]
\centering\small
\caption{\textbf{Full-method comparison} on LLaVA-1.5-7B, grouped by quantizer (AWQ, MLSys 2024; MBQ, CVPR 2025; QIG, CVPR 2026; SRR, ICML 2026); bits are real bits/weight. POPE accuracy by split in Table~\ref{tab:pope_acc}. MME: per-question accuracy (official scores in Table~\ref{tab:mme_official}). act.-weighted: activation-weighted reconstruction (QERA/EoRA objective). Corrections: mean over three calibration seeds. Bold: best in group among the quantized models; gray rows (FP16, 4-bit) are references and are not ranked.}
\label{tab:stdmetrics}
\setlength{\tabcolsep}{2.8pt}
\begin{tabular}{ll|c|cc|cc|c}
\toprule
& & real & \multicolumn{2}{c|}{teacher disagree.\ \% $\downarrow$} & \multicolumn{2}{c|}{POPE (3 splits)} & MME \\
Quantizer & correction & bits/w & POPE & MME & acc & F1 & acc \\
\midrule

\multirow{3}{*}{AWQ} & none & 3.16 & 3.84 & 11.75 & 84.66 & 82.70 & 74.98 \\
 & + act.-weighted & 3.55 & 2.42 & 9.80 & 85.46 & 84.01 & 74.96 \\
\rowcolor{ours} & \textbf{+ \oqerlab{}} & 3.55 & \textbf{1.55} & \textbf{7.86} & \textbf{85.55} & \textbf{84.18} & \textbf{75.89} \\
\midrule
\multirow{3}{*}{MBQ} & none & 3.16 & 3.42 & 10.66 & 84.90 & 83.08 & 75.15 \\
 & + act.-weighted & 3.55 & 2.16 & 9.00 & \textbf{85.75} & \textbf{84.32} & 75.62 \\
\rowcolor{ours} & \textbf{+ \oqerlab{}} & 3.55 & \textbf{1.52} & \textbf{7.99} & 85.64 & 84.19 & \textbf{76.02} \\
\midrule
\multirow{3}{*}{QIG} & none & 3.16 & 4.47 & 10.95 & 84.28 & 82.01 & 75.53 \\
 & + act.-weighted & 3.55 & 2.05 & 10.83 & \textbf{85.59} & \textbf{84.21} & 74.73 \\
\rowcolor{ours} & \textbf{+ \oqerlab{}} & 3.55 & \textbf{1.50} & \textbf{8.93} & 85.42 & 84.02 & \textbf{75.86} \\
\midrule
SRR & preserve-then-quantize & 3.55 & 2.30 & 9.56 & 85.67 & 84.41 & 75.15 \\
QIG & finer grid (g32) & 3.63 & 1.93 & 9.31 & 85.52 & 83.98 & 75.15 \\
\midrule
\textcolor{gray}{\textit{FP16 reference}} & \textcolor{gray}{\textit{--}} & \textcolor{gray}{\textit{16}} & \textcolor{gray}{\textit{0}} & \textcolor{gray}{\textit{0}} & \textcolor{gray}{\textit{85.90}} & \textcolor{gray}{\textit{84.59}} & \textcolor{gray}{\textit{78.56}} \\
\textcolor{gray}{\textit{AWQ}} & \textcolor{gray}{\textit{W4 g128}} & \textcolor{gray}{\textit{4.16}} & \textcolor{gray}{\textit{1.48}} & \textcolor{gray}{\textit{4.89}} & \textcolor{gray}{\textit{85.53}} & \textcolor{gray}{\textit{84.17}} & \textcolor{gray}{\textit{77.21}} \\
\bottomrule
\end{tabular}
\end{table}

\begin{table}[H]
\centering\small
\caption{POPE accuracy (\%) per split and the two components of the accuracy change relative to the teacher, LLaVA-1.5-7B, mean over three calibration seeds. Broken: teacher-correct answers the corrected model changes (of 7{,}731). Lucky: teacher-wrong answers it changes, which become correct (of 1{,}269). Over the 9{,}000 questions, accuracy (\%) $=$ teacher accuracy $+\,100\,(\text{lucky}-\text{broken})/9{,}000$. Split columns: POPE adversarial, random and popular; bold: better of the two corrections.}
\label{tab:pope_acc}
\setlength{\tabcolsep}{4pt}
\begin{tabular}{ll|ccc|cc}
\toprule
Quantizer & correction & adversarial & random & popular & broken $\downarrow$ & lucky \\
\midrule
AWQ & activation-weighted & 83.42 & 87.10 & 85.87 & 128.7 & 89.3 \\
 & \oqer{} & \textbf{83.54} & \textbf{87.17} & \textbf{85.94} & \textbf{85.3} & 54.0 \\
MBQ & activation-weighted & \textbf{83.82} & \textbf{87.20} & \textbf{86.23} & 103.7 & 90.3 \\
 & \oqer{} & 83.69 & 87.13 & 86.11 & \textbf{80.0} & 57.0 \\
QIG & activation-weighted & \textbf{83.51} & \textbf{87.19} & \textbf{86.06} & 106.3 & 78.0 \\
 & \oqer{} & 83.31 & 87.11 & 85.83 & \textbf{89.0} & 45.7 \\
\midrule
FP16 teacher & & 84.07 & 87.33 & 86.30 & 0 & 0 \\
\bottomrule
\end{tabular}
\end{table}
\oqer{} changes fewer of the teacher's correct answers on every quantizer, but it also reproduces more of the teacher's errors, and the second effect can outweigh the first. Over the nine runs, 947 answers agree with the teacher only under \oqer{} and 391 only under the activation-weighted correction. The teacher is correct on 55.9\% of the former and 70.6\% of the latter, so on the items where the two corrections disagree, following the teacher yields little accuracy. These accuracy differences are within resampling noise and change sign across seeds on MBQ; we therefore report them but do not optimise for them.

Table~\ref{tab:qig_paired} gives the paired gains of \oqer{} within one QIG checkpoint, and Table~\ref{tab:stdmetrics_full} lists every full-method row with the official MME scores.
\begin{table}[H]
\centering\small
\caption{Gains of \oqer{} on one QIG checkpoint over the alternatives of Table~\ref{tab:stdmetrics}, pooled over three calibration seeds; POPE columns use the adversarial split only (Table~\ref{tab:stdmetrics} aggregates three splits), so the two tables differ. $\Rnet$: additional share of the QIG disagreements removed, in points. $^\dagger$: significant.}
\label{tab:qig_paired}
\setlength{\tabcolsep}{4pt}
\begin{tabular}{lc|cc|cc}
\toprule
& & \multicolumn{2}{c|}{POPE-adversarial} & \multicolumn{2}{c}{MME} \\
\oqer{} compared with & bits/w & $\Rnet$ & F1 & $\Rnet$ & acc \\
\midrule
+ activation-weighted (QERA/EoRA) & 3.55 & $+12.3^\dagger$ & $-0.24$ & $+17.3^\dagger$ & $+1.14^\dagger$ \\
QIG alone & 3.16 & -- & $+1.27^\dagger$ & -- & $+0.34$ \\
finer grid, group 64 & 3.31 & $+28.2^\dagger$ & $-0.70^\dagger$ & $+11.5^\dagger$ & $+0.17$ \\
finer grid, group 32 & 3.63 & $+8.5$ & $-0.01$ & $+3.5$ & $+0.72$ \\
\bottomrule
\end{tabular}
\end{table}

\begin{table}[H]
\centering\small
\caption{Full-method comparison, all rows (LLaVA-1.5-7B, seed 0 unless noted; $^\ast$mean over three seeds). POPE-adv.: adversarial split; perc./cog./total: official MME perception, cognition and total scores; disagree.\ \%: share of questions answered differently from the FP16 teacher.}
\label{tab:stdmetrics_full}
\setlength{\tabcolsep}{4pt}\resizebox{\linewidth}{!}{%
\begin{tabular}{llc|cc|ccc|cc}
\toprule
& & real & \multicolumn{2}{c|}{POPE-adv.} & \multicolumn{3}{c|}{MME} & \multicolumn{2}{c}{disagree.\ \%} \\
Method (venue) & quantizer / correction & bits/w & acc & F1 & perc. & cog. & total & POPE & MME \\
\midrule
FP16 & -- & 16 & 84.07 & 82.92 & 1454.2 & 328.6 & 1782.8 & 0.00 & 0.00 \\
AWQ (MLSys 2024) & W3 g128 & 3.16 & 83.20 & 81.36 & 1367.0 & 348.9 & 1715.9 & 4.47 & 11.75 \\
AWQ (MLSys 2024) & W3 g64 & 3.31 & 83.60 & 82.53 & 1369.9 & 333.2 & 1703.1 & 3.33 & 10.95 \\
MBQ (CVPR 2025) & W3 g128 & 3.16 & 83.07 & 81.39 & 1388.7 & 287.5 & 1676.2 & 4.07 & 10.66 \\
QIG (CVPR 2026) & W3 g128 & 3.16 & 83.03 & 80.83 & 1391.4 & 321.1 & 1712.5 & 5.23 & 10.95 \\
QIG (CVPR 2026) & W3 g32 & 3.63 & 83.53 & 82.11 & 1393.2 & 285.7 & 1678.9 & 2.27 & 9.31 \\
QIG (CVPR 2026) & W3 g64 & 3.31 & 83.63 & 82.80 & 1397.4 & 285.0 & 1682.4 & 3.30 & 10.19 \\
\midrule
QERA / EoRA objective (ICLR 2025 / ICLR 2026 W) & AWQ W3 + activation-weighted $r{=}64$ & 3.55 & 83.43 & 82.09 & 1351.6 & 339.6 & 1691.2 & 2.77 & 9.98 \\
SRR (ICML 2026) & preserve-then-quantize, joint refit, rank 64 & 3.55 & 83.30 & 82.25 & 1393.3 & 295.4 & 1688.6 & 2.83 & 9.56 \\
SRR (ICML 2026), split refit & preserve-then-quantize, rank $64-k^\star$ error fit & 3.55 & 83.40 & 82.56 & 1345.2 & 315.0 & 1660.2 & 3.33 & 10.91 \\
MBQ + activation-weighted & MBQ W3 + QERA/EoRA objective $r{=}64$ & 3.55 & 83.90 & 82.63 & 1378.1 & 298.2 & 1676.3 & 2.57 & 8.76 \\
MBQ + \oqerlab{} & MBQ W3 + decision-weighted $r{=}64$ & 3.55 & 83.67 & 82.30 & 1381.3 & 305.7 & 1687.0 & 1.93 & 7.75 \\
QIG + activation-weighted & QIG W3 + QERA/EoRA objective $r{=}64$ & 3.55 & 83.63 & 82.46 & 1345.3 & 302.9 & 1648.2 & 2.43 & 10.99 \\
QIG + \oqerlab{} & QIG W3 + decision-weighted $r{=}64$ & 3.55 & 83.40 & 82.19 & 1377.8 & 323.9 & 1701.7 & \textbf{1.73} & 8.68 \\
QIG + activation-weighted, $r{=}128$ & QIG W3 + QERA/EoRA objective $r{=}128$ & 3.95 & 83.83 & 82.87 & 1373.4 & 328.6 & 1701.9 & 2.57 & 10.24 \\
QIG + \oqerlab{}, $r{=}128$ & QIG W3 + decision-weighted $r{=}128$ & 3.95 & 83.43 & 82.24 & 1398.3 & 330.0 & 1728.3 & \textbf{1.63} & 7.75 \\
\textbf{\oqerlab{}}$^\ast$ & AWQ W3 + decision-weighted $r{=}64$ & 3.55 & 83.54 & 82.34 & 1370.9 & 325.0 & 1695.9 & 1.90 & 7.86 \\
AWQ + activation-weighted, $r{=}128$ & AWQ W3 + QERA/EoRA objective $r{=}128$ & 3.95 & 83.67 & 82.57 & 1363.2 & 349.3 & 1712.4 & 2.73 & 9.27 \\
\oqer{}, $r{=}128$ & AWQ W3 + decision-weighted $r{=}128$ & 3.95 & 83.47 & 82.22 & 1401.4 & 328.6 & 1730.0 & 1.73 & 7.88 \\
\midrule
AWQ (MLSys 2024) & W4 g128, reference & 4.16 & 83.53 & 82.36 & 1443.1 & 316.4 & 1759.5 & 1.80 & 4.89 \\
\bottomrule
\end{tabular}}
\end{table}

\section{Official MME Scores and Why They Can Fall While Accuracy Rises}
\label{app:mme_official}
The official score adds, over 14 subtasks, $100\times$accuracy and $100\times$accuracy+ (both questions of an image answered correctly), so every subtask carries the same weight whatever its size. The eight subtasks with at most 60 questions hold 17\% of the questions but 57\% of the attainable points: one question there is worth 1.7--2.5 accuracy points plus a share of the pair bonus, against 0.25--0.7 on the six large subtasks (scene, landmark, artwork, celebrity, posters, commonsense reasoning).

\begin{table}[H]
\centering\small
\caption{Official MME scores (perception: 10 subtasks, max 2000; cognition: 4 subtasks, max 800) for the rows of Tables~\ref{tab:stdmetrics} and~\ref{tab:models}; corrections are three-seed means. Bold: best within each group among the quantized models; gray rows (FP16, 4-bit) are references, not ranked. Why these can move against per-question accuracy: Appendix~\ref{app:mme_official}.}
\label{tab:mme_official}
\setlength{\tabcolsep}{4pt}\resizebox{\linewidth}{!}{%
\begin{tabular}{ll|c|ccc}
\toprule
& & real & \multicolumn{3}{c}{MME official score} \\
Quantizer (venue) & correction & bits/w & perception & cognition & total \\
\midrule
\multirow{3}{*}{AWQ (MLSys 2024)} & none & 3.16 & 1367.0 & \textbf{348.9} & \textbf{1715.9} \\
 & + activation-weighted (QERA/EoRA) & 3.55 & 1344.2 & 339.8 & 1684.0 \\
\rowcolor{ours} & \textbf{+ \oqerlab{}} & 3.55 & \textbf{1370.9} & 325.0 & 1695.9 \\
\midrule
\multirow{3}{*}{MBQ (CVPR 2025)} & none & 3.16 & \textbf{1388.7} & 287.5 & 1676.2 \\
 & + activation-weighted & 3.55 & 1381.7 & 295.8 & 1677.5 \\
\rowcolor{ours} & \textbf{+ \oqerlab{}} & 3.55 & 1366.1 & \textbf{320.5} & \textbf{1686.6} \\
\midrule
\multirow{3}{*}{QIG (CVPR 2026)} & none & 3.16 & \textbf{1391.4} & \textbf{321.1} & \textbf{1712.5} \\
 & + activation-weighted & 3.55 & 1349.5 & 313.8 & 1663.4 \\
\rowcolor{ours} & \textbf{+ \oqerlab{}} & 3.55 & 1377.0 & 319.5 & 1696.5 \\
\midrule
SRR (ICML 2026) & preserve-then-quantize, rank 64 & 3.55 & 1393.3 & 295.4 & 1688.6 \\
QIG (CVPR 2026) & finer grid, group 32 & 3.63 & 1393.2 & 285.7 & 1678.9 \\
\midrule
\textcolor{gray}{\textit{FP16}} & \textcolor{gray}{\textit{--}} & \textcolor{gray}{\textit{16}} & \textcolor{gray}{\textit{1454.2}} & \textcolor{gray}{\textit{328.6}} & \textcolor{gray}{\textit{1782.8}} \\
\textcolor{gray}{\textit{AWQ (MLSys 2024)}} & \textcolor{gray}{\textit{W4 g128, reference}} & \textcolor{gray}{\textit{4.16}} & \textcolor{gray}{\textit{1443.1}} & \textcolor{gray}{\textit{316.4}} & \textcolor{gray}{\textit{1759.5}} \\
\midrule
\multicolumn{6}{l}{\emph{Qwen2.5-VL-7B-Instruct, AWQ-style W3 g128}} \\
\multirow{3}{*}{Qwen2.5-VL-7B} & none & 3.16 & 1658.2 & \textbf{579.6} & 2237.8 \\
 & + activation-weighted (QERA/EoRA) & 3.55 & \textbf{1689.1} & 572.5 & 2261.6 \\
\rowcolor{ours} & \textbf{+ \oqerlab{}} & 3.55 & 1687.7 & 579.3 & \textbf{2267.0} \\
\textcolor{gray}{\textit{FP16 (Qwen2.5-VL-7B)}} & \textcolor{gray}{\textit{--}} & \textcolor{gray}{\textit{16}} & \textcolor{gray}{\textit{1690.9}} & \textcolor{gray}{\textit{619.6}} & \textcolor{gray}{\textit{2310.5}} \\
\midrule
\multirow{3}{*}{LLaVA-1.5-13B} & none & 3.16 & \textbf{1396.6} & 269.3 & \textbf{1665.8} \\
 & + activation-weighted (QERA/EoRA) & 3.47 & 1380.5 & \textbf{269.8} & 1650.2 \\
\rowcolor{ours} & \textbf{+ \oqerlab{}} & 3.47 & 1380.4 & 266.9 & 1647.3 \\
\textcolor{gray}{\textit{FP16 (LLaVA-1.5-13B)}} & \textcolor{gray}{\textit{--}} & \textcolor{gray}{\textit{16}} & \textcolor{gray}{\textit{1409.1}} & \textcolor{gray}{\textit{263.2}} & \textcolor{gray}{\textit{1672.3}} \\
\bottomrule
\end{tabular}}
\end{table}

\paragraph{The damage and the repair sit where the score gives little weight.} On LLaVA-1.5-7B, FP16 answers 72--84 more questions correctly than the 3-bit models on the large subtasks, but only 0--4 more on the small ones, so the small subtasks offer no headroom. Relative to no correction, \oqer{} (three-seed mean) gains 25 / 12 / 23 questions on the large subtasks for AWQ / QIG / MBQ, worth $+18$ / $+6$ / $+23$ points, and changes the small subtasks by a net 2--4 questions, which already costs 38 / 22 / 13 points. The official total therefore moves by $-20$ / $-16$ / $+10$ points, while per-question accuracy rises by 0.91 / 0.34 / 0.87pp. Resampling images within subtasks gives 95\% intervals of roughly $\pm 60$ points for these score differences, all of which contain zero.

\paragraph{Restoring the teacher also restores its errors.} MME answers are binary, so every disagreement with FP16 changes correctness, and 34--36\% of the 3-bit disagreements turn a wrong teacher answer into a right one. A correction that moves the model back towards FP16 undoes some of these: for AWQ, \oqer{} repairs 107 teacher-correct answers and breaks 50, but also undoes 62 of the lucky answers and creates 26 new ones. On cognition, where 3-bit AWQ is right on 22 questions the teacher gets wrong and wrong on 24 it gets right, the 3-bit score (348.9) exceeds FP16 (328.6); \oqer{} brings cognition to 319--325 on all three quantizers, close to FP16, from above for AWQ and from below for MBQ.

For these reasons the main text reports per-question accuracy, which weights every question equally (Tables~\ref{tab:models} and~\ref{tab:stdmetrics}), and gives the official score here for completeness.
\jharxiv{\reb{\S\ref{sec:practice} separates broken and chance-correct answers on every backbone (Table~\ref{tab:decomp}).}
}

\section{Where Flips Happen: Examples on Qwen2.5-VL-7B}
\label{app:qwen_examples}
\begin{figure}[H]
\centering
\includegraphics[width=0.96\linewidth]{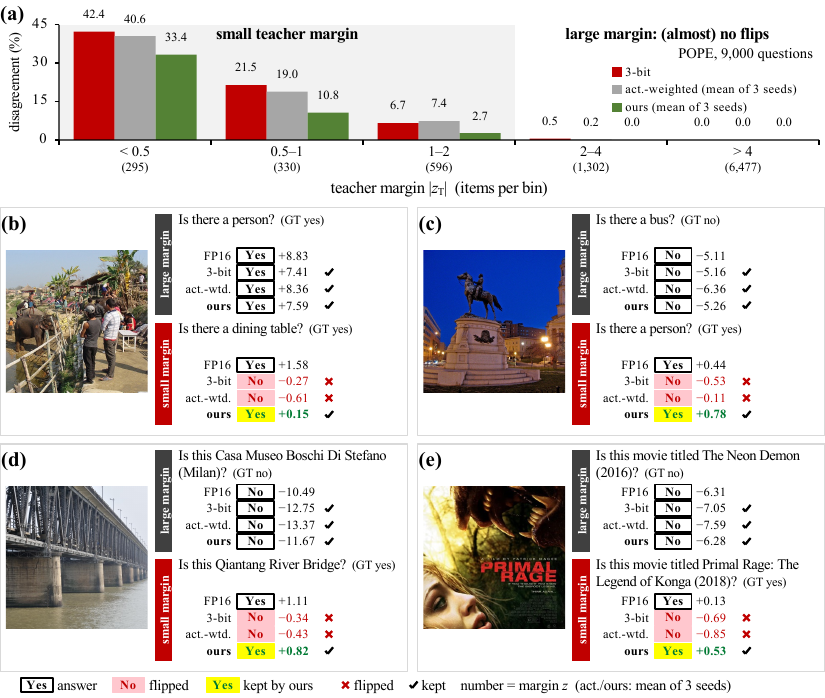}
\caption{\textbf{Flips happen at small teacher margins} (Qwen2.5-VL-7B, AWQ-style W3 g128, rank 64). (a) Disagreement with the FP16 teacher by teacher-margin bin, POPE, three splits (bin sizes in parentheses; corrections: mean over three calibration seeds). (b)--(e) One image per panel with two questions: a large-margin question (all models keep the teacher's answer) and a small-margin question on the same image (the 3-bit model and the activation-weighted correction flip; \oqer{} keeps the answer). Strips show the answer margin $\log p(\text{yes})-\log p(\text{no})$ (positive = ``yes''); dots are calibration seeds, bars their mean; values beyond the axis are printed. (b,c) POPE; (d,e) MME.}
\label{fig:qwen_examples}
\end{figure}

Figure~\ref{fig:qwen_examples} relates the flips of Qwen2.5-VL-7B to the teacher margin. Panel (a) bins all 9{,}000 POPE questions by $|z_T|$: disagreement with the teacher is confined to small margins (none above $|z_T|=4$), and it is in these bins that \oqer{} removes the most disagreements (below $|z_T|=1$: 33\% and 11\% against 41\% and 19\% for the activation-weighted correction). Panels (b)--(e) take one image each and contrast a question with a large teacher margin, which every model answers like the teacher, with a question on the same image whose teacher margin is small, which the 3-bit model and the activation-weighted correction flip and \oqer{} keeps on all three calibration seeds. Such questions are few: 10 distinct POPE questions and 5 MME questions show this pattern on all seeds, and the opposite pattern (kept by the activation-weighted correction on every seed and by \oqer{} on none) occurs for one POPE question.

\section{Limitations}\label{sec:limits}
The decision direction is defined for single-token readouts; the fidelity improvement also holds under short greedy generation with the official answer parsers (Table~\ref{tab:gen}) \reb{and on open-ended and multiple-choice benchmarks (Appendix~\ref{app:broader}), with corrections that are still calibrated on yes/no questions; generation of long responses such as captions is not evaluated}, and for GQA the margin is taken on the first generated token while flips are counted on the full answer, so margin sign and answer disagreement coincide exactly only for the yes/no and letter readouts.
Standard accuracy metrics barely separate the corrections (on MBQ and QIG the activation-weighted correction is marginally ahead in POPE accuracy); fidelity, not accuracy, is what we optimise\reb{, and on binary readouts restoring the teacher also removes chance-correct answers (Table~\ref{tab:decomp})}.
\jharxiv{Several output gradients are effective, but their relative performance varies across settings; \reb{we do not derive a rule for choosing among them from first principles, but teacher disagreement needs no labels, so the gradient and the rank can be selected on unlabelled held-out data (Table~\ref{tab:devsel}).}
}

\begin{jharxivblock}
\begin{rebblock}
\paragraph{Supported scope.} On LLaVA-1.5-7B with AWQ-style 3-bit weights, the all-layer rank sweep supports the correction from rank 8 on POPE and from rank 64 on MME (Table~\ref{tab:rank_all}). At rank 64 the gain holds on binary readouts for three backbones and three quantizers at 3 bits (Tables~\ref{tab:fidelity} and~\ref{tab:models}), and with short generated answers for the three backbones with AWQ-style 3-bit weights (Table~\ref{tab:gen}, seed 0). At 4 bits on LLaVA-1.5-7B a correction still lowers teacher disagreement, but \oqer{} is ahead of activation weighting only on POPE (Appendix~\ref{app:tradeoff}). With generated answers the fidelity gain extends to two open-ended benchmarks and to MMBench on LLaVA-1.5-7B (Tables~\ref{tab:nonbinary} and~\ref{tab:multichoice}); long responses are not covered. At rank 8 on layers 0--11 the advantage over activation weighting depends on the benchmark ($-10.4$ points on POPE, not significant, and $+8.6^\dagger$ on MME; Table~\ref{tab:rank}), so the evidence does not support such budgets. On multiple-choice readouts the result is mixed (ahead on MMBench, level on ScienceQA-IMG; Table~\ref{tab:multichoice}), and the ScienceQA pilot favours a candidate-normalised likelihood over the fixed-rival margin (Appendix~\ref{app:gradchoice}), so we claim no general gain there. A corrected 3-bit model does not replace a 4-bit model: when a full extra bit fits the budget, the 4-bit model keeps more teacher answers on MME (Appendix~\ref{app:tradeoff}).
\end{rebblock}
\end{jharxivblock}

\section{Captured Error Energy}
\label{app:energy}
\begin{table}[H]
\centering\small
\caption{Fraction of $\|\Delta W\|^2$ captured under the Frobenius and gradient-weighted norms (rank 64, seed 0), and net recovery. The table shows which objective each correction reduces; the decision-weighted energy does not order all arms by net recovery (e.g.\ diagonal $C_g$). Both columns are $1-\text{(squared residual)}/\text{(squared }\Delta W)$, averaged over linears; negative Frobenius values mean the squared residual grew. The decision-weighted column uses the regularised $\widetilde C_g$ of the run in which the row was built: margin gradient (m) or likelihood gradient (l). Values are comparable only within a column group of the same $C_g$. Under the margin $\widetilde C_g$, no rank-64 correction can exceed \oqer{} (0.906), because \eqref{eq:dec} is the exact optimum for that metric.}
\label{tab:energy}
\setlength{\tabcolsep}{3.5pt}
\begin{tabular}{lcccc}
\toprule
Correction & Frobenius & decision-weighted ($C_g$) & POPE-adv. $\Rnet$ & MME $\Rnet$ \\
\midrule
LoRC (rank 64, layers 0--11) & 0.072 & 0.111 (m) & 6.0 & 9.0 \\
LoRC & 0.065 & 0.094 (l) & 15.7 & $-10.0$ \\
LQER (diagonal activation scaling) & 0.043 & 0.154 (l) & 3.7 & 16.5 \\
activation-weighted & 0.033 & 0.606 (m) & 38.1 & 15.1 \\
diagonal $C_x$ and $C_g$ & 0.024 & 0.368 (l) & 28.4 & 3.9 \\
diagonal $C_g$, full $C_x$ & $-0.020$ & 0.688 (l) & 20.1 & 6.1 \\
margin-gradient weighted (\oqer{}) & $-0.091$ & 0.906 (m) & 54.5 & 31.9 \\
likelihood-gradient variant & $-0.102$ & 0.916 (l) & 59.7 & 31.9 \\
\bottomrule
\end{tabular}
\end{table}

\section{Residual Decomposition of the Corrected Models}
\label{app:sigma}
\paragraph{Residual analysis.} Refitting \eqref{eq:model} on the corrected models (Table~\ref{tab:sigma_decomp}), \oqer{} has the smallest residual on the lowest teacher-margin quintile and the largest slope $\beta$.
Residual variance alone does not rank fidelity, however: on POPE, the diagonal-$C_g$ correction has lower residual variance than activation weighting, both globally and on the lowest quintile, but more answer disagreements, and the model's predicted flip rates order these two arms the wrong way.
The intercept and slope matter as well, so this analysis describes the corrected models rather than explaining the ranking of every arm.
\jharxiv{\reb{Appendix~\ref{app:marginbin} reports teacher disagreement by teacher-margin bin and states what the model does and does not explain.}
}

\begin{table}[H]
\centering\small
\caption{Fit of \eqref{eq:model} per arm (seed 0). $a$, $\beta$, $\sigma$: intercept, slope and residual standard deviation of \eqref{eq:model} fitted to the corrected model; $\sigma_{Q1}$: residual standard deviation on the lowest teacher-margin quintile. pred.\ \%: flip rate predicted by averaging \eqref{eq:fliprate} over the benchmark; obs.\ \%: observed flip rate, with the rate on the lowest quintile in parentheses. $\sigma_{Q1}$ with $\beta$ generally tracks the flip rate (exception: the likelihood variant has a slightly larger $\sigma_{Q1}$ than \oqer{} but fewer POPE flips); the global $\sigma$ does not.}
\label{tab:sigma_decomp}
\setlength{\tabcolsep}{3pt}
\resizebox{\linewidth}{!}{%
\begin{tabular}{l|cccccc|cccccc}
\toprule
& \multicolumn{6}{c|}{POPE-adversarial} & \multicolumn{6}{c}{MME} \\
Arm & $a$ & $\beta$ & $\sigma$ & $\sigma_{Q1}$ & pred.\ \% & obs.\ \% (Q1) & $a$ & $\beta$ & $\sigma$ & $\sigma_{Q1}$ & pred.\ \% & obs.\ \% (Q1) \\
\midrule
3-bit & 0.01 & 0.853 & 0.536 & 0.612 & 4.3 & 4.5 (21.3) & $-$0.05 & 0.762 & 0.606 & 0.530 & 13.7 & 11.8 (36.8) \\
LoRC & $-$0.01 & 0.864 & 0.453 & 0.518 & 3.8 & 3.8 (18.3) & $-$0.02 & 0.759 & 0.661 & 0.572 & 13.9 & 12.9 (40.4) \\
LQER & 0.01 & 0.878 & 0.518 & 0.597 & 4.0 & 4.3 (20.7) & $-$0.02 & 0.802 & 0.561 & 0.473 & 11.7 & 9.8 (34.3) \\
QERA / EoRA & $-$0.02 & 0.894 & 0.453 & 0.445 & 3.8 & 2.8 (13.8) & $-$0.05 & 0.802 & 0.532 & 0.468 & 11.9 & 10.0 (33.5) \\
diag.\ $C_x$ and $C_g$ & 0.01 & 0.849 & 0.436 & 0.467 & 3.4 & 3.2 (15.8) & 0.00 & 0.756 & 0.590 & 0.511 & 12.4 & 11.3 (35.8) \\
diag.\ $C_g$, full $C_x$ & $-$0.05 & 0.876 & 0.381 & 0.427 & 3.5 & 3.6 (17.3) & $-$0.01 & 0.782 & 0.593 & 0.535 & 12.3 & 11.0 (35.8) \\
likelihood variant & 0.01 & 0.915 & 0.383 & 0.359 & 2.8 & 1.8 (9.0) & 0.00 & 0.818 & 0.483 & 0.430 & 9.7 & 8.0 (29.3) \\
\reb{whole-prompt LM loss} & \reb{0.02} & \reb{0.870} & \reb{0.374} & \reb{0.376} & \reb{2.8} & \reb{2.2 (11.0)} & \reb{$-$0.03} & \reb{0.814} & \reb{0.467} & \reb{0.429} & \reb{10.1} & \reb{8.0 (29.1)} \\
\oqer{} & 0.02 & 0.921 & 0.376 & 0.354 & 2.7 & 2.0 (10.2) & $-$0.03 & 0.854 & 0.478 & 0.426 & 9.9 & 8.0 (28.0) \\
3-bit, group 64 & $-$0.04 & 0.831 & 0.413 & 0.440 & 3.9 & 3.3 (16.5) & $-$0.05 & 0.811 & 0.593 & 0.497 & 12.8 & 11.0 (38.5) \\
3-bit, group 32 & 0.06 & 0.874 & 0.377 & 0.411 & 2.5 & 2.5 (12.7) & $-$0.02 & 0.863 & 0.528 & 0.454 & 10.4 & 10.2 (36.2) \\
4-bit & $-$0.04 & 1.007 & 0.244 & 0.256 & 2.0 & 1.8 (9.0) & $-$0.06 & 0.950 & 0.268 & 0.240 & 6.3 & 4.9 (23.0) \\
\bottomrule
\end{tabular}}
\end{table}

\begin{jharxivblock}
\begin{rebblock}
\section{Reading Guide and Runs Added in the Revision}
\label{app:guide}
\paragraph{Names of the corrections.} The tables use several names for the same correction. \emph{\oqer{}}, ``decision-weighted'' and ``margin-gradient weighted'' all mean the correction built from the answer-margin gradient with the full output moment $C_g$. ``Activation-weighted'' (also ``act.-w.'' or ``QERA/EoRA objective'') is the same correction with $C_g=I$. The ``likelihood-gradient variant'' replaces the margin by the likelihood of the quantized model's top-1 answer token. Table~\ref{tab:guide} lists the evaluation set, the calibration seeds and the correction behind each table of the main text. Net recovery depends on the evaluation set: for \oqer{} it is 57.5\% on POPE-adversarial (Table~\ref{tab:main}) and 59.7\% on the three POPE splits (Table~\ref{tab:structure_ctl}). Numbers should therefore be compared within a table only.
\end{rebblock}
\begin{table}[H]
\rebcol\centering\small
\rebtab{10}\caption{Evaluation set, calibration seeds and correction behind the tables of the main text (LLaVA-1.5-7B, AWQ-style W3 g128 unless noted). POPE-adv.: adversarial split, 3{,}000 questions; POPE: three splits, 9{,}000 questions; MME: 2{,}374 questions.}
\label{tab:guide}
\setlength{\tabcolsep}{5pt}
\begin{tabular}{llll}
\toprule
Table & evaluation set & calibration seeds & correction \\
\midrule
\ref{tab:main} & POPE-adv., MME & three (mean) & rank 64 and 32, all layers \\
\ref{tab:fidelity} & POPE, MME & three (mean) & rank 64, all layers; AWQ, MBQ, QIG \\
\ref{tab:models} & POPE, MME & three (mean) & rank 64, all layers; three backbones \\
\ref{tab:baselines} & POPE-adv., MME & seed 0 & rank 64, all layers \\
\ref{tab:structure_ctl} & POPE, MME & three (mean) & rank 64, all layers; two backbones \\
\ref{tab:gradsrc} & POPE-adv., MME & three (mean) & rank 64, all layers \\
\bottomrule
\end{tabular}
\end{table}
\begin{rebblock}
\paragraph{Quantized checkpoints.} The experiments of the submission use one quantized model, which we call checkpoint A. The experiments added in the revision ran on other machines, where the AWQ-style quantization had to be run again, and the result is not bit-identical. They used RTX A6000, RTX PRO 6000 and A100 GPUs, with PyTorch 2.8.0 for the simulated runs and PyTorch 2.2.1 with auto-gptq 0.7.1 for the real kernels (Transformers 4.45.2 throughout). We name the re-quantized models B (a server with RTX A6000 GPUs; Tables~\ref{tab:nonbinary} and~\ref{tab:multichoice}), C (RTX PRO 6000; Tables~\ref{tab:rank_all}, \ref{tab:devsel} and~\ref{tab:anisotropy}) and D (the packed model used with the real kernels; Table~\ref{tab:tradeoff}). The 3-bit answers of B and C agree with those of checkpoint A on 99.2--99.6\% of the POPE-adversarial questions and on 97.1--98.2\% of the MME questions; for D the figures are 98.9\% and 95.7\%. Tables~\ref{tab:decomp} and~\ref{tab:marginbin} need no new run and re-aggregate the stored outputs of checkpoint A.

This has two consequences for how the added tables are built. First, a difference of a few percent between checkpoints is as large as some of the effects we measure, so no table compares rows from different checkpoints. Each added table measures its own uncorrected, activation-weighted and \oqer{} rows, and we interpret only the differences within it. Second, the jobs on these machines quantize the model again each time they start. On the machine of B this is deterministic: two runs one week apart give bit-identical margins of the 3-bit model on all POPE-adversarial and MME questions, so the rows of Tables~\ref{tab:nonbinary} and~\ref{tab:multichoice} share one quantized model. On the machine of C we could not verify this. There the activation-weighted correction and \oqer{} of one seed are built and evaluated in a single job on the same quantized weights (Tables~\ref{tab:rank_all} and~\ref{tab:devsel}), so their comparison is paired, but the seeds do not share one uncorrected model, and the four other gradient sources of Table~\ref{tab:devsel} come from separate jobs. The added tables therefore report teacher disagreement, which is defined against the FP16 teacher alone, and give net recovery, which needs the flip set of the uncorrected model, for seed 0 only. In Table~\ref{tab:tradeoff} the correction factors were computed on checkpoint B and added to checkpoint D. The factors come from the server that runs the calibration, and the packed model for the real kernels was built on another machine, so the two quantization runs are not bit-identical and the factors were fitted to a slightly different residual than the one they correct. This works against both corrections alike. The shares of disagreements that the corrections remove are close to those on checkpoint A: at rank 64 \oqer{} removes 57\% (POPE) and 35\% (MME) of the disagreements of the uncorrected model in Table~\ref{tab:tradeoff}, against 60\% and 33\% in Table~\ref{tab:stdmetrics}, and the activation-weighted correction removes 36\% and 19\%, against 37\% and 17\%.

The main comparison repeats on checkpoint C. At rank 64 and seed 0, \oqer{} exceeds the activation-weighted correction by $+19.3^\dagger$ / $+19.4^\dagger$ net recovery on POPE-adversarial / MME (95\% intervals [$+9.2$, $+29.9$] and [$+8.6$, $+29.9$]; 57.2\% against 37.9\% and 27.9\% against 8.5\%; checkpoint A, three seeds: $+23.1^\dagger$ / $+16.5^\dagger$, Table~\ref{tab:main}), and over three seeds its teacher disagreement is significantly lower on both benchmarks (Table~\ref{tab:rank_all}). Statistics follow Appendix~\ref{app:stats}.

\paragraph{One calibration image is also an evaluation image.} A check of the image identifiers for the revision found that one of the images used for the statistics of calibration seed 0 is also an MME image (4 of the 2{,}374 MME questions). Seeds 1 and 2 and the 32 AWQ calibration images have no such overlap, and no calibration image is in POPE. Without these four questions the three-seed net recovery on MME changes from 16.61\% to 16.67\% for the activation-weighted correction and from 33.09\% to 33.21\% for \oqer{}.
\end{rebblock}
\end{jharxivblock}

\begin{jharxivblock}
\begin{rebblock}
\section{Fidelity, Memory and Latency with Real Kernels: Details}
\label{app:tradeoff}
The submission measured memory with real low-bit kernels (Table~\ref{tab:latency}) but fidelity and accuracy with simulated quantization, and it compared the corrected 3-bit model with a 4-bit model only in simulation. Table~\ref{tab:tradeoff} measures all of these together for LLaVA-1.5-7B. Every configuration is packed into auto-gptq CUDA kernels (3 and 4 bits) and evaluated on POPE and MME with these kernels. The simulated pipeline is then run from the same packed integer weights, scales and zero points, so the two can differ only through arithmetic. Memory and time are measured at batch 1 on one RTX A6000 that runs nothing else (checkpoint D with the seed-0 factors of checkpoint B, which were computed on another machine; Appendix~\ref{app:guide} discusses this mismatch). Peak memory uses one 607-token POPE prompt with 64 generated tokens and is given in GiB ($2^{30}$ bytes). The time per token is the median over 200 POPE-adversarial prompts with 64 forced tokens and greedy decoding, after 10 warm-up prompts.

\paragraph{Does the simulation match the real kernels?} In this setting it does. The two give the same answer on 99.80--100\% of the 11{,}374 questions, their teacher disagreement differs by at most 0.11 points, and the largest difference between their answer margins on any question in any configuration is 0.078 log-odds (mean below 0.01). This covers one model, one kernel family and one seed, and we do not claim it beyond them.
\end{rebblock}
\begin{table}[H]
\rebcol\centering\small
\rebtab{5}\caption{Fidelity, memory and latency with real kernels (LLaVA-1.5-7B, calibration seed 0, batch 1; checkpoint D with the factors of checkpoint B, Appendix~\ref{app:guide}). All rows of one bit-width use the same packed weights, and both corrections of the 3-bit model come from one calibration run. Stored: size of the stored quantized weights and FP16 factors of the language backbone, in GiB ($2^{30}$ bytes). Peak: peak allocated memory for one 607-token POPE prompt and 64 generated tokens, in GiB. ms/token: median time per decoded token over 200 prompts. Memory and time are measured on one RTX A6000; the fidelity runs used RTX A6000 and A100 GPUs. Teacher disagreement and accuracy: POPE (three splits) and MME, evaluated with the real kernels. Same answer: share of questions on which the real kernel and the simulated pipeline, run from the same packed integer weights, scales and zero points, give the same answer (POPE / MME). Bits/weight are computed from the stored bytes; for the 3-bit rows they are 0.01 below the values of the main tables, which count each zero point with four bits.}
\label{tab:tradeoff}
\setlength{\tabcolsep}{3pt}
\resizebox{\linewidth}{!}{%
\begin{tabular}{ll|c|ccc|cc|cc|c}
\toprule
& & & stored & peak & ms/ & \multicolumn{2}{c|}{teacher disagree.\ \% $\downarrow$} & \multicolumn{2}{c|}{accuracy \%} & same answer \\
weights (kernel) & correction & bits/w & (GiB) & (GiB) & token & POPE & MME & POPE & MME & as simulated \% \\
\midrule
W3 g128 (CUDA) & none & 3.15 & 2.38 & 4.59 & 161.2 & 4.41 & 11.96 & 84.27 & 74.43 & 100.00 / 99.87 \\
 & \oqer{}, rank 32 & 3.35 & 2.52 & 4.73 & 163.2 & 2.59 & 8.13 & 85.38 & 75.82 & 99.80 / 99.92 \\
 & activation-weighted, rank 64 & 3.55 & 2.67 & 4.88 & 164.2 & 2.84 & 9.65 & 85.39 & 74.81 & 99.90 / 99.83 \\
 & \oqer{}, rank 64 & 3.55 & 2.67 & 4.88 & 164.2 & \textbf{1.88} & \textbf{7.83} & 85.56 & 76.12 & 99.99 / 99.96 \\
\midrule
W4 g128 (CUDA) & none & 4.16 & 3.14 & 5.09 & 102.8 & 1.80 & 5.27 & 85.50 & 77.17 & 99.97 / 99.87 \\
 & \oqer{}, rank 32 & 4.36 & 3.28 & 5.24 & 102.0 & 0.96 & \textbf{3.45} & 85.72 & 78.05 & 100.00 / 99.92 \\
 & \oqer{}, rank 64 & 4.55 & 3.43 & 5.39 & 102.3 & \textbf{0.94} & 3.79 & 85.44 & 78.05 & 99.96 / 99.87 \\
\bottomrule
\end{tabular}}
\end{table}
\begin{rebblock}
\paragraph{A corrected 3-bit model or a 4-bit model?} With \oqer{} at rank 64, the 3-bit model stores 2.67\,GiB against 3.14\,GiB for the 4-bit model and has a similar teacher disagreement on POPE (1.88\% against 1.80\%; we did not test equivalence). On MME the 4-bit model keeps clearly more teacher answers (5.27\% against 7.83\%). It needs more memory at run time (5.09\,GiB at peak, against 4.73\,GiB for the 3-bit model with rank 32 and 4.88\,GiB with rank 64), but with the available kernels it decodes faster, because the 3-bit CUDA kernel is slower than the 4-bit one (102.8 against 164.2\,ms per token for the corrected 3-bit model). If the kernel and the memory budget allow a full extra bit, raising the bit-width is the better choice.

The correction is the option in the remaining cases. The first is a checkpoint or kernel format that is given. The second is a budget below one bit. Rank 32 adds 0.20 bits/weight and lowers the teacher disagreement of the 3-bit model from 4.41\% to 2.59\% on POPE and from 11.96\% to 8.13\% on MME. On checkpoint A it removes 46.0\% / 29.6\% of the disagreements, whereas spending a similar budget on a finer grid removes 25.4\% / 6.8\% (group 64, 3.31 bits/weight) and 43.3\% / 13.3\% (group 32, 3.63 bits/weight; Table~\ref{tab:isobit}). The third is the highest bit-width that fits. Added to the 4-bit model, rank 32 lowers teacher disagreement from 1.80\% to 0.96\% on POPE and from 5.27\% to 3.45\% on MME in Table~\ref{tab:tradeoff}.

At 4 bits the benefit comes from correcting at all, and less from the output weighting. Over three calibration seeds in simulation (checkpoint B), the 4-bit model disagrees with the teacher on 1.64\% (POPE) and 4.80\% (MME) of the questions. At rank 64 the activation-weighted correction lowers this to 1.39\% and 3.72\%, and \oqer{} to 0.98\% and 3.72\%. \oqer{} is significantly ahead on POPE ($-0.40$ points, 95\% interval [$-0.73$, $-0.09$]) and level on MME. The advantage of output weighting reported in this paper is therefore mainly a result for 3 bits.

\paragraph{Cost.} The correction runs as a separate FP16 branch $A(Bx)$ next to the low-bit kernel. On the CUDA kernels this is hardly visible: on the 3-bit model rank 32 adds 2.0\,ms per token (163.2 against 161.2, $+1.2\%$) and rank 64 adds 3.0\,ms with either correction (164.2, $+1.9\%$), and on the 4-bit model the three medians are close (102.0 at rank 32 and 102.3 at rank 64, against 102.8 without a correction). A second A6000 host, where each kernel was measured with and without the correction on one GPU, gives a similar picture: ranks 32 and 64 add 1.6\% and 1.9\% to the 3-bit model (165.2 and 165.7 against 162.6\,ms) and 2.8\% and 3.0\% to the 4-bit model (101.7 and 101.9 against 99.0\,ms). These kernels are slow, however (FP16: 31.9\,ms per token on the first host and 26.1\,ms on the second). With the faster exllamav2 kernel, which exists for 4 bits only, the 4-bit model takes 22.2\,ms per token and the unfused branch raises this by about 50\%, to 33.3\,ms at rank 32 and 33.6\,ms at rank 64 (second host, one GPU for all three). On the first host the overhead varied with the rank ($+92\%$ at rank 32 and $+46\%$ at rank 64; 25.9, 49.8 and 37.9\,ms). The A100 measurement of Appendix~\ref{app:latency} shows the same (10.7 against 17.2\,ms at rank 64, $+62\%$). On a fast kernel the branch is therefore a large part of the decoding time. Fusing the two kernels, as SVDQuant does for diffusion models~\citep{li2025svdquant}, would remove most of this overhead. We did not implement it and make no speed claim.
\end{rebblock}
\end{jharxivblock}

\begin{jharxivblock}
\begin{rebblock}
\section{All-Layer Rank Sweep and Selection on Held-Out Data}
\label{app:selection}
This appendix addresses two questions about the default configuration: for which ranks the gain holds when all layers are corrected, and whether the choice of the answer margin and of rank 64 depends on the test sets.

\paragraph{Which ranks?} Table~\ref{tab:rank} varies the rank on layers 0--11 only, and at rank 8 the sign of the difference changes between POPE and MME. Table~\ref{tab:rank_all} repeats the sweep on all 32 layers with three calibration seeds (checkpoint C). Because the seeds on this checkpoint do not share one uncorrected model (Appendix~\ref{app:guide}), the table reports teacher disagreement. On POPE-adversarial \oqer{} is significantly below the activation-weighted correction at every rank, from 3.09\% against 4.38\% at rank 8 to 1.76\% against 2.57\% at rank 128. On MME the difference is significant from rank 64 upward (7.81\% against 9.91\% at rank 64). At ranks 16 and 32 it has the same sign but is within resampling noise, and at rank 8 \oqer{} is not ahead (10.88\% against 10.32\%). The uncorrected model disagrees on 4.83\% and 10.87\%. For MME the evidence therefore supports a gain only from rank 64.
\end{rebblock}
\begin{table}[H]
\rebcol\centering\small
\rebtab{8}\caption{All-layer rank sweep (LLaVA-1.5-7B, W3 g128, three calibration seeds; checkpoint C, Appendix~\ref{app:guide}): teacher disagreement (\%, lower is better), three-seed mean. Extra bits: FP16 factors per quantized weight. Diff.: activation-weighted minus \oqer{}, pooled over seeds (pp); $^\dagger$: significant. Uncorrected 3-bit model: 4.83\% (POPE-adversarial) and 10.87\% (MME).}
\label{tab:rank_all}
\setlength{\tabcolsep}{4pt}
\begin{tabular}{lc|ccc|ccc}
\toprule
& extra & \multicolumn{3}{c|}{POPE-adversarial} & \multicolumn{3}{c}{MME} \\
$r$ & bits/w & act.-w. & \oqer{} & diff. & act.-w. & \oqer{} & diff. \\
\midrule
8 & $+0.05$ & 4.38 & \textbf{3.09} & 1.29$^\dagger$ & 10.32 & 10.88 & $-$0.56 \\
16 & $+0.10$ & 4.21 & \textbf{2.47} & 1.74$^\dagger$ & 10.31 & 9.67 & 0.63 \\
32 & $+0.20$ & 3.18 & \textbf{2.44} & 0.73$^\dagger$ & 8.96 & 8.41 & 0.55 \\
64 & $+0.40$ & 2.96 & \textbf{1.91} & 1.04$^\dagger$ & 9.91 & \textbf{7.81} & 2.11$^\dagger$ \\
128 & $+0.79$ & 2.57 & \textbf{1.76} & 0.81$^\dagger$ & 9.46 & \textbf{7.26} & 2.20$^\dagger$ \\
\bottomrule
\end{tabular}
\end{table}
\begin{rebblock}
\paragraph{How the defaults were chosen.} The two defaults were fixed in different ways. The answer margin was the first output gradient we ran. It follows from the flip analysis of \S\ref{sec:analysis}, and the other gradient sources of Table~\ref{tab:gradsrc} were implemented afterwards as controls, so it was not selected by comparing gradient sources. The flip analysis itself uses the evaluation benchmarks, so the choice is not independent of them. The rank was not fixed in advance. Ranks 8, 32 and 64 were first compared on POPE-adversarial and MME (layers 0--11, seed 0; Table~\ref{tab:rank}) before the all-layer rank-64 experiments, so the choice of rank 64 is not free of test-set selection.

\paragraph{Selection without the test sets.} To check that the result does not rest on that choice, we repeated the selection on data that plays no part in the evaluation. Teacher disagreement needs no labels, so it can be measured on any unlabelled images. We use the COCO questions of Appendix~\ref{app:strength}. None of their 1{,}500 images is in POPE or in the calibration sets. Six of them also occur in MME, and the 12 questions on these images are left out, which leaves 2{,}988 questions. Each correction is built on checkpoint C, and the configuration with the lowest disagreement on these questions is selected (Table~\ref{tab:devsel}). At rank 64 the answer margin and the answer likelihood have the same disagreement, 1.45\%, the lowest of all gradient sources (difference 0.00 points, 95\% interval [$-0.19$, $+0.19$]). The two language-model losses reach 1.86\% and activation weighting 2.29\%, against 3.05\% without a correction. The lowest observed disagreement therefore belongs to the default and its likelihood variant, and on the test sets these two do not differ significantly (for the likelihood variant $-3.7$ [$-9.9$, $+1.7$] points of net recovery on POPE-adversarial and $-3.1$ [$-7.5$, $+1.2$] on MME). At rank 32 the teacher-response likelihood is lowest (1.65\%), with the answer likelihood (1.70\%) and the answer margin (1.74\%) close behind. The candidates of this selection are the six gradient sources at ranks 32 and 64. Within them, rank 64 with the answer margin or the answer likelihood gave the lowest observed disagreement on the held-out data. As the other gradient sources ran as separate jobs (Appendix~\ref{app:guide}), we read this as consistent with the default and not as a ranking of all six. It does not make the original choice of the rank independent of the test sets, and we have not tested the procedure on other data distributions.
\end{rebblock}
\begin{table}[H]
\rebcol\centering\small
\rebtab{7}\caption{Selection on held-out data (2{,}988 COCO dev questions, no labels; three-seed means; dev columns on checkpoint C, where the activation-weighted and the answer-margin rows of one seed share one job and the other rows come from separate jobs, Appendix~\ref{app:guide}). Dev: teacher disagreement (\%, lower is better) at rank 32 and 64; uncorrected 3-bit model: 3.05\%. Test: net recovery (\%) of the rank-64 correction on POPE-adversarial and MME, from the runs of Table~\ref{tab:gradsrc} on checkpoint A.}
\label{tab:devsel}
\setlength{\tabcolsep}{5pt}
\begin{tabular}{l|cc|cc}
\toprule
& \multicolumn{2}{c|}{dev disagreement \%} & \multicolumn{2}{c}{test $\Rnet$, rank 64} \\
$C_g$ from & rank 32 & rank 64 & POPE-adversarial & MME \\
\midrule
none (activation-weighted) & 2.35 & 2.29 & 34.3 & 16.6 \\
last-24-token LM loss & 2.06 & 1.86 & 45.5 & 26.3 \\
whole-prompt LM loss & 2.01 & 1.86 & 52.5 & 28.6 \\
teacher-response likelihood & \textbf{1.65} & 1.55 & 54.0 & 28.0 \\
answer likelihood & 1.70 & \textbf{1.45} & 53.7 & 30.0 \\
answer margin (\oqer{}) & 1.74 & \textbf{1.45} & 57.5 & 33.1 \\
\bottomrule
\end{tabular}
\end{table}
\begin{rebblock}
\paragraph{Multiple-choice readouts.} A fixed nearest rival protects the teacher's answer against one competitor, whereas a $K$-way answer can flip to any of them. In the ScienceQA pilot of Appendix~\ref{app:gradchoice}, the likelihood renormalised over the choice letters is ahead of the fixed-rival margin, and both exceed activation-only weighting. One pilot does not establish a rule for $K$-way readouts. On two full benchmarks the margin-weighted default gives a mixed result: on MMBench it is ahead of activation weighting in fidelity and in accuracy ($+2.18$pp$^\dagger$), and on the ScienceQA-IMG test set the two are level (Table~\ref{tab:multichoice}). We therefore claim no general gain for such readouts and give no rule for the gradient there (Appendix~\ref{sec:limits}). For two candidates the gradient of the candidate-normalised likelihood has the direction of the margin gradient, up to a per-example scale (Appendix~\ref{app:derivations}).
\end{rebblock}
\end{jharxivblock}

\begin{jharxivblock}
\begin{rebblock}
\section{Broken and Chance-Correct Answers: Details}
\label{app:decomp}
Table~\ref{tab:decomp} (\S\ref{sec:practice}) answers why a large fidelity gain shows up as a small accuracy change. A quantized model can disagree with the teacher in two ways. It can break an answer the teacher had right, or it can change an answer the teacher had wrong, which on a yes/no question makes it right by chance. Restoring the teacher removes both kinds. In the six cells of the table, between 30\% (72 of 243, Qwen2.5-VL-7B on POPE) and 44\% (94 of 213, LLaVA-1.5-13B on POPE) of the 3-bit disagreements are of the second kind, so even a correction that restored the teacher completely would return only part of the lost accuracy. The table uses the runs of Table~\ref{tab:models}, and Table~\ref{tab:pope_acc} gives the same split for the three quantizers on POPE.

The effect is largest for LLaVA-1.5-13B on MME. \oqer{} lowers the broken answers from 143 to 106.3, the lowest of the three models, but it also removes 47.0 of the 109 chance-correct answers, and accuracy ends 0.44\,pp below the uncorrected model (95\% interval [$-1.35$, $+0.53$]). The official MME score of this model moves in the same direction for the same reason (Appendix~\ref{app:mme_official}).

\oqer{} has the fewest broken answers in all six cells. Its accuracy is significantly above that of the activation-weighted correction in three of them, LLaVA-1.5-7B on MME ($+0.93$pp$^\dagger$), LLaVA-1.5-13B on POPE ($+0.40$pp$^\dagger$) and Qwen2.5-VL-7B on POPE ($+0.97$pp$^\dagger$), and within resampling noise in the other three. With the QIG quantizer on MME the difference is $+1.14$pp$^\dagger$ (Table~\ref{tab:qig_paired}). For the MBQ and QIG quantizers on LLaVA-1.5-7B, \oqer{} also breaks the fewest answers. On MME the counts for the 3-bit model, the activation-weighted correction and \oqer{} are 167, 141.7 and 125.0 with MBQ and 166, 174.0 and 138.0 with QIG, and on POPE the 3-bit models break 199 and 274 answers (corrected models: Table~\ref{tab:pope_acc}). Against the uncorrected 3-bit model, the accuracy of \oqer{} is significantly higher in four of the six cells (LLaVA-1.5-7B on POPE $+0.90$ [$+0.37$, $+1.46$], LLaVA-1.5-13B on POPE $+0.43$ [$+0.02$, $+0.82$], Qwen2.5-VL-7B on POPE $+0.83$ [$+0.37$, $+1.31$] and on MME $+1.00$ [$+0.29$, $+1.68$]) and not significantly different in the other two (LLaVA-1.5-7B on MME $+0.91$ [$-0.11$, $+1.95$], LLaVA-1.5-13B on MME $-0.44$ [$-1.35$, $+0.53$]).
\end{rebblock}
\end{jharxivblock}

\begin{jharxivblock}
\begin{rebblock}
\section{Open-Ended and Multiple-Choice Benchmarks}
\label{app:broader}
The main experiments use yes/no questions. Tables~\ref{tab:nonbinary} and~\ref{tab:multichoice} test whether the fidelity gain is limited to them. The corrections of the main experiments are applied unchanged to two open-ended benchmarks (GQA~\citep{hudson2019gqa}, TextVQA~\citep{singh2019textvqa}) and two multiple-choice benchmarks (ScienceQA-IMG~\citep{lu2022scienceqa}, MMBench~\citep{liu2024mmbench}). They were built from yes/no calibration questions, and nothing is re-calibrated for the new tasks (rank 64, three seeds, checkpoint B). Each model generates its answer, the official lmms-eval metric scores it, and a model disagrees with the teacher when its normalised answer or its parsed option differs from that of the FP16 model.

\paragraph{Fidelity.} \oqer{} has the lowest teacher disagreement and the fewest broken answers on all four benchmarks. Against the activation-weighted correction the difference is largest on MMBench (30.1\% against 32.5\% of the questions) and GQA (12.29\% against 13.42\%). On ScienceQA-IMG the two are level (15.98\% against 16.13\%), which matches the limit for multiple-choice readouts discussed in Appendix~\ref{app:selection}.

\paragraph{Accuracy.} Accuracy is a separate question. \oqer{} is significantly above the activation-weighted correction on TextVQA ($+0.64$pp$^\dagger$) and MMBench ($+2.18$pp$^\dagger$) and not separable from it on GQA ($+0.12$pp) and ScienceQA-IMG ($-0.35$pp). The tables therefore support a fidelity gain on all four benchmarks and an accuracy gain on two. Long responses such as captions are not evaluated (Appendix~\ref{sec:limits}).
\end{rebblock}
\begin{table}[H]
\rebcol\centering\small
\rebtab{2}\caption{Open-ended benchmarks (LLaVA-1.5-7B, W3 g128, rank 64, three-seed means; generated answers, official lmms-eval metrics; checkpoint B, Appendix~\ref{app:guide}). Disagree.: normalised answer differs from that of the FP16 teacher (\%). Broken: teacher-correct answers that the model changes (on GQA the changed answer is wrong; on TextVQA it can still earn credit, see below). Chance-correct: share of the 3-bit disagreements on which the teacher is wrong and the changed answer is correct (\%). $^\dagger$: accuracy significantly above the activation-weighted correction. Questions: 12{,}578 (GQA) and 5{,}000 (TextVQA). GQA is scored by exact match, so accuracy equals teacher accuracy plus (chance-correct $-$ broken)$/N$. TextVQA accuracy is the VQA accuracy with partial credit; for the broken and chance-correct counts an answer is correct when its credit is at least 0.3, so this identity does not hold for these counts. In VQA credit it holds exactly: relative to the teacher the 3-bit model loses 272.4 and gains 139.6 points of credit, and \oqer{} loses 213.1 and gains 123.5.}
\label{tab:nonbinary}
\setlength{\tabcolsep}{4pt}
\resizebox{\linewidth}{!}{%
\begin{tabular}{l|ccc|ccc|c|cccc}
\toprule
& \multicolumn{3}{c|}{teacher disagree.\ \% $\downarrow$} & \multicolumn{3}{c|}{broken $\downarrow$} & chance- & \multicolumn{4}{c}{accuracy \%} \\
Benchmark & 3-bit & act.-w. & \oqer{} & 3-bit & act.-w. & \oqer{} & correct \% & FP16 & 3-bit & act.-w. & \oqer{} \\
\midrule
GQA (testdev) & 15.81 & 13.42 & \textbf{12.29} & 719 & 574.7 & \textbf{521.7} & 26.7 & 60.56 & 59.07 & 59.57 & 59.69 \\
TextVQA (val) & 30.96 & 28.27 & \textbf{27.09} & 381 & 347.3 & \textbf{312.0} & 9.7 & 48.05 & 45.40 & 45.62 & 46.26$^\dagger$ \\
\bottomrule
\end{tabular}}
\end{table}
\begin{table}[H]
\rebcol\centering\small
\rebtab{3}\caption{Multiple-choice benchmarks; setting and columns as in Table~\ref{tab:nonbinary}, with the parsed option letter as the answer. ScienceQA-IMG: 2{,}017 questions, exact match. MMBench: all columns are per circular question (1{,}164 questions, each asked with rotated options). A question is correct only if every copy is answered correctly, and a model agrees with the teacher only if it gives the same answer on every copy. The bootstrap for $^\dagger$ resamples the questions.}
\label{tab:multichoice}
\setlength{\tabcolsep}{4pt}
\resizebox{\linewidth}{!}{%
\begin{tabular}{l|ccc|ccc|c|cccc}
\toprule
& \multicolumn{3}{c|}{teacher disagree.\ \% $\downarrow$} & \multicolumn{3}{c|}{broken $\downarrow$} & chance- & \multicolumn{4}{c}{accuracy \%} \\
Benchmark & 3-bit & act.-w. & \oqer{} & 3-bit & act.-w. & \oqer{} & correct \% & FP16 & 3-bit & act.-w. & \oqer{} \\
\midrule
ScienceQA-IMG (test) & 18.05 & 16.13 & \textbf{15.98} & 134 & 128.3 & \textbf{122.0} & 32.1 & 66.04 & 65.20 & 65.38 & 65.03 \\
MMBench-EN (dev) & 33.8 & 32.5 & \textbf{30.1} & 107 & 106.0 & \textbf{79.3} & 10.9 & 62.37 & 56.87 & 56.90 & 59.08$^\dagger$ \\
\bottomrule
\end{tabular}}
\end{table}
\end{jharxivblock}

\begin{jharxivblock}
\begin{rebblock}
\section{Disagreement by Teacher-Margin Bin and What the Margin Model Explains}
\label{app:marginbin}
The flip analysis of \S\ref{sec:analysis} predicts that quantization changes answers where the teacher's margin is small. Table~\ref{tab:marginbin} checks this directly. The evaluation questions are sorted into bins by the teacher margin $|z_T|$, and for each bin the table gives the share of questions on which a model disagrees with the teacher (rank 64, three-seed means, stored outputs of checkpoint A).

The prediction holds. On POPE-adversarial no model disagrees with the teacher above a margin of 2, while the 3-bit model disagrees on 31.2\% of the questions below 0.5. The corrections act where the flips are. The lead of \oqer{} over the whole-prompt loss is largest in the bin from 0.5 to 1 (1.76 points), where disagreement falls from 15.4\% to 7.1\% with activation weighting, to 3.3\% with the whole-prompt loss and to 1.5\% with \oqer{}. The whole-prompt loss stays close to \oqer{} throughout (20.4\% against 19.9\% in the lowest bin), and on MME it is ahead in one bin (8.65\% against 9.17\% from 0.5 to 1) and behind in the next (1.35\% against 0.73\%), in line with Table~\ref{tab:gradsrc}. The same binning for Qwen2.5-VL-7B is in Figure~\ref{fig:qwen_examples}a.
\end{rebblock}
\begin{table}[H]
\rebcol\centering\small
\rebtab{9}\caption{Teacher disagreement (\%) by teacher-margin bin (LLaVA-1.5-7B, W3 g128, rank 64, three-seed means). POPE-adv.: adversarial split, 3{,}000 questions, the POPE split that the whole-prompt run of the main experiments covers. $n$: questions in the bin. All four columns are re-aggregated from the stored outputs of checkpoint A and share one teacher and one uncorrected model.}
\label{tab:marginbin}
\setlength{\tabcolsep}{5pt}
\begin{tabular}{llc|cccc}
\toprule
Benchmark & $|z_T|$ bin & $n$ & 3-bit & act.-weighted & whole-prompt loss & \oqer{} \\
\midrule
POPE-adv. & $<0.5$ & 263 & 31.18 & 25.60 & 20.41 & \textbf{19.90} \\
 & 0.5--1 & 266 & 15.41 & 7.14 & 3.26 & \textbf{1.50} \\
 & 1--2 & 537 & 2.05 & 0.31 & 0.25 & \textbf{0.12} \\
 & 2--4 & 1313 & 0.00 & 0.00 & 0.00 & 0.00 \\
 & $>4$ & 621 & 0.00 & 0.00 & 0.00 & 0.00 \\
\midrule
MME & $<0.5$ & 504 & 36.71 & 31.61 & 29.96 & \textbf{27.78} \\
 & 0.5--1 & 447 & 13.65 & 11.33 & \textbf{8.65} & 9.17 \\
 & 1--2 & 642 & 4.67 & 3.12 & 1.35 & \textbf{0.73} \\
 & 2--4 & 634 & 0.47 & 0.42 & 0.16 & 0.16 \\
 & $>4$ & 147 & 0.00 & 0.00 & 0.00 & 0.00 \\
\bottomrule
\end{tabular}
\end{table}
\begin{rebblock}
\paragraph{What the margin model explains.} The model of Appendix~\ref{app:margin} places the disagreements at small teacher margins, and it separates activation-only from full output weighting. \oqer{} has a larger slope and a smaller low-margin residual than the activation-weighted correction on both benchmarks ($\beta$ 0.921 against 0.894 and $\sigma_{Q1}$ 0.354 against 0.445 on POPE; Table~\ref{tab:sigma_decomp}), and the predicted flip rates order the two correctly (2.7\% against 3.8\% on POPE, 9.9\% against 11.9\% on MME). It does not explain the order among the output-weighted variants or the diagonal arm (Appendix~\ref{app:sigma}). For the whole-prompt loss the fit gives $\beta=0.870$ and $\sigma_{Q1}=0.376$ on POPE. We therefore use the model as motivation (\S\ref{sec:analysis}) and as a description of the corrected models, not as the mechanism that ranks every arm.
\end{rebblock}
\end{jharxivblock}

\begin{jharxivblock}
\begin{rebblock}
\section{Layer-Wise Anisotropy of the Two Weightings}
\label{app:anisotropy}
\S\ref{sec:samebudget} reports a result that looks contradictory at first: \oqer{} reconstructs the weights and the layer outputs worse than the activation-weighted correction and still keeps more answers. Table~\ref{tab:anisotropy} looks at the two moments behind this. For every linear we measure how much of the residual a rank-64 correction captures under two metrics, the activation metric ($\widetilde C_g=I$, the error of the layer output) and the decision metric (the same error weighted by the margin $\widetilde C_g$), as defined in Appendix~\ref{app:derivations}. We also report the effective rank $(\sum_j\lambda_j)^2/\sum_j\lambda_j^2$ of $C_x$ and $C_g$, which is low when a few directions dominate (checkpoint C, calibration seed 0).

Each correction is ahead under its own metric, as it must be. Under the activation metric the activation-weighted correction captures 60.7\% of the residual energy and \oqer{} 53.6\%. Under the decision metric the order reverses, 60.6\% against 90.5\%. The activation-weighted correction thus leaves about 40\% of the error that the margin gradient weights.

The gap grows with depth. In layers 22--31 the activation-weighted correction captures 49--58\% of the decision-weighted energy of the attention projections and \oqer{} 99\%. There $C_g$ is concentrated (effective rank 1.6--3.4) and $C_x$ is not (14.6--16.1). In layers 0--10 the two corrections are closer (81--86\% against 93--98\%), and $C_g$ is the broader of the two moments. The mean effective rank over all linears is similar (14.6 for $C_g$, 12.4 for $C_x$), so the difference is one of depth and not of overall rank. These are statistics of the moments and of the captured energy, and they do not by themselves show that the answer depends causally on these directions. Linears whose large side uses a diagonal moment (gate and up outputs, down input) are excluded from the corresponding effective rank.
\end{rebblock}
\begin{table}[H]
\rebcol\centering\small
\rebtab{4}\caption{Effective rank of the input and output moments and captured residual energy of the two rank-64 corrections (LLaVA-1.5-7B, W3 g128, seed 0; checkpoint C, Appendix~\ref{app:guide}). Energy: $\eta$ of Appendix~\ref{app:derivations} under the activation metric and under the decision metric, activation-weighted / \oqer{}.}
\label{tab:anisotropy}
\setlength{\tabcolsep}{5pt}
\begin{tabular}{l|cc|cc}
\toprule
& \multicolumn{2}{c|}{effective rank} & \multicolumn{2}{c}{captured energy, act.-w.\ / \oqer{}} \\
Linears & $C_x$ & $C_g$ & activation metric & decision metric \\
\midrule
all 224 linears & 12.4 & 14.6 & 0.607 / 0.536 & 0.606 / 0.905 \\
\midrule
attention q, layers 0--10 & 5.8 & 12.7 & 0.828 / 0.753 & 0.844 / 0.980 \\
attention q, layers 11--21 & 8.5 & 6.2 & 0.704 / 0.599 & 0.719 / 0.980 \\
attention q, layers 22--31 & 16.1 & 2.3 & 0.560 / 0.430 & 0.557 / 0.991 \\
\midrule
attention k, layers 0--10 & 5.8 & 15.0 & 0.830 / 0.760 & 0.839 / 0.972 \\
attention k, layers 11--21 & 8.5 & 8.1 & 0.711 / 0.611 & 0.746 / 0.981 \\
attention k, layers 22--31 & 16.1 & 3.4 & 0.565 / 0.440 & 0.584 / 0.990 \\
\midrule
attention v, layers 0--10 & 5.8 & 14.2 & 0.799 / 0.719 & 0.806 / 0.958 \\
attention v, layers 11--21 & 8.5 & 2.4 & 0.678 / 0.568 & 0.664 / 0.987 \\
attention v, layers 22--31 & 16.1 & 1.6 & 0.528 / 0.398 & 0.491 / 0.996 \\
\midrule
attention o, layers 0--10 & 4.1 & 67.3 & 0.861 / 0.824 & 0.860 / 0.934 \\
attention o, layers 11--21 & 19.9 & 5.2 & 0.681 / 0.583 & 0.676 / 0.975 \\
attention o, layers 22--31 & 14.6 & 1.6 & 0.630 / 0.527 & 0.568 / 0.994 \\
\midrule
MLP down, all layers & -- & 25.2 & 0.107 / 0.054 & 0.119 / 0.856 \\
\bottomrule
\end{tabular}
\end{table}
\end{jharxivblock}

\begin{jharxivblock}
\begin{rebblock}
\section{Extended Positioning Against Prior Work}
\label{app:related_ext}
\paragraph{What is not new.} Four ingredients of \oqer{} exist in prior work and are not claimed. The object of the correction, the residual of a fixed quantized checkpoint, comes from LoRC, LQER, QERA and EoRA. The two-sided weighting and its closed form appear in K-FAC-type factorisations, LSVD and OBD-LLM. Full rather than per-channel moments are used there as well. The combination of the three on the residual of a quantized model is reported by OBD-LLM for LLMs. The answer margin is not required either, since the whole-prompt loss recovers almost as much (Table~\ref{tab:gradsrc}).

\paragraph{What the paper adds.} The paper adds controlled evidence for a setting these works do not study, the repair of a quantized VLM under a small rank budget with agreement with the teacher's answers as the target. First, reconstruction quality and answer preservation come apart for a quantization residual. The activation-weighted correction is the exact optimum for the layer-output error, yet \oqer{} removes more disagreements at the same rank and still does so at half the rank (Tables~\ref{tab:main}, \ref{tab:structure_ctl} and~\ref{tab:energy}; Appendix~\ref{app:anisotropy}). Second, on LLaVA-1.5-7B the gain benefits substantially from the aligned off-diagonal structure of the output moment: the diagonal control keeps every per-channel weight, the sign-flipped control keeps these and the spectrum as well, and both still lose most of it (Table~\ref{tab:structure_ctl}). On Qwen2.5-VL-7B this is significant on POPE and unresolved on MME. Third, the gain holds as an add-on to three quantizers and on three backbones (Tables~\ref{tab:fidelity} and~\ref{tab:models}). The significant contrasts are output-gradient against activation-only weighting ($+23.1^\dagger$ / $+16.5^\dagger$) and the answer margin against the windowed LSVD-inspired loss ($+11.9^\dagger$ / $+6.8^\dagger$). The lead of the margin over the whole-prompt loss ($+5.0$ / $+4.5$) is within resampling noise (Table~\ref{tab:gradsrc}).

\paragraph{Loss-aware factorisation (LSVD, OBD-LLM).} LSVD derives a loss-aware SVD from a second-order approximation of the model loss with Kronecker-factored Fisher information and allocates rank across layers, as a low-rank compression of the weights for low-precision VLM inference. It factorises the weight itself, so the quantized matrix is not a given checkpoint. OBD-LLM~\citep{li2026obdllm} derives a closed-form low-rank decomposition of LLM weights from a Kronecker factorisation of the Hessian, which whitens the weight on both sides. As an extension (its Sections 4.3 and 5.3), it fits a low-rank adapter to the residual of an LLM that is already quantized with GPTQ at 3 bits or pruned, whitened by the input moment and the full output-gradient moment of the next-token loss, and it reports lower perplexity and higher zero-shot accuracy than an unweighted SVD and EoRA. On $\Delta W$ this is the same form of objective as ours, and it is the closest prior work. \oqer{} differs in the setting and in the evidence. It studies VLMs, takes the gradient of the model's own answer, measures agreement with the teacher's answers rather than perplexity, and adds the structure controls, the comparison of gradient sources and the flip analysis. In our setting the counterpart of the OBD-LLM weighting is the whole-prompt loss of Table~\ref{tab:gradsrc}, which recovers 52.5\% / 28.6\% against 57.5\% / 33.1\% for the answer margin, a difference within resampling noise. This is a control at the level of the objective. We did not run the OBD-LLM implementation.

\paragraph{Preserve-then-quantize (SVDQuant, SRR).} SVDQuant~\citep{li2025svdquant} targets 4-bit weight and activation quantization of diffusion models: it migrates outliers from the activations to the weights, keeps a low-rank branch of the weight at 16 bits, obtained by an SVD, and quantizes the remainder. As in SRR, the quantized matrix is produced after the low-rank part, and the decomposition is not weighted on the output side. Table~\ref{tab:stdmetrics} compares with SRR, the method of this family for LLMs, at the same correction storage.

\paragraph{Token-aware compensation (Quant Experts).} Quant Experts compensates the weight and activation quantization error of a VLM with a shared low-rank adapter for the error common to most tokens and with routed low-rank experts for token-specific error, selected per token. It decides where on the input side (channels, tokens) the error is compensated. \oqer{} is one static term per linear on a fixed checkpoint, needs no training, and decides which output directions its rank is spent on. The two choices are complementary: the output weighting can be used to build the shared adapter.
\end{rebblock}
\begin{table}[H]
\rebcol\centering\small
\rebtab{6}\caption{Table~\ref{tab:compare} extended with SVDQuant and OBD-LLM (same columns; LSVD and \oqer{} repeated for reference). $^\ast$In its low-rank compensation extension for quantized or pruned LLMs; its main method factorises the weight itself.}
\label{tab:compare_ext}
\setlength{\tabcolsep}{5pt}
\begin{tabular}{lccccc}
\toprule
Method (venue) & fixed $W_Q$ & input & output & full & VLM \\
\midrule
SVDQuant (ICLR 2025) & \xmark & \xmark & \xmark & \xmark & \xmark \\
OBD-LLM (arXiv 2026)$^\ast$ & \cmark & \cmark & \cmark & \cmark & \xmark \\
LSVD (NeurIPS 2026) & \xmark & \cmark & \cmark & \cmark & \cmark \\
\midrule
\textbf{\oqerlab{}} & \cmark & \cmark & \cmark & \cmark & \cmark \\
\bottomrule
\end{tabular}
\end{table}
\end{jharxivblock}

\end{document}